%% file: main.tex
\documentclass[11pt]{article}
\PassOptionsToPackage{numbers,sort&compress}{natbib}
\usepackage{smureport}
\usepackage{fvextra}
\usepackage{wrapfig}
\setcitestyle{numbers,square,comma}
\definecolor{cvprblue}{rgb}{0.21,0.49,0.74}

\title{ResiSight: Adapting Decoders to Visual Token Compression
via On-Policy Self-Distillation}
\smuinstitute{} % hide the large SMU title/header
\smubrand{} % hide the “Research Reports” label next to the SMU logo
\author{Jiatong Si\textsuperscript{*}\quad
  Zhengyang Liang\textsuperscript{*}\quad
  Zhihan Zhang\quad
  Lizi Liao}
\smuaffiliations{Singapore Management University}
\smuauthorsnote{} % move equal-contribution note to the abstract box instead
\smucontact{\href{mailto:jiatongsi@smu.edu.sg}{jiatongsi@smu.edu.sg}, \href{mailto:zhengyang.l.2025@phdcs.smu.edu.sg}{zhengyang.l.2025@phdcs.smu.edu.sg}\\
  {\sffamily\bfseries Homepage:} \url{https://liang-zhengyang.github.io/resisight/}}
\smushorttitle{ResiSight}
\smudate{November 28, 2026}
\smunote{\textsuperscript{*}Equal contribution.}
\smukeywordlist{} % hide keywords

\hypersetup{
  pdftitle={ResiSight: Adapting Decoders to Visual Token Compression via On-Policy Self-Distillation},
  pdfauthor={Jiatong Si, Zhengyang Liang, Zhihan Zhang, Lizi Liao}% <- plain-text author list
}

\newcommand{\figslot}[1]{%
  \fbox{\parbox[c][1.6cm][c]{0.93\linewidth}{\centering\small #1}}%
}
\newcommand{\resultgain}[2]{#1\,{\scriptsize(#2)}}
\newcommand{\ans}[1]{\textit{#1}}  % model answer words (Yes/No) in italics

\DeclareMathOperator{\JS}{JS}

\DeclareMathOperator{\Cov}{Cov}
\newcommand{\E}{\mathbb E}

\begin{document}
\maketitle
% Main text only: pages are filled to the bottom margin.
\flushbottom
\input{main-content}
\raggedbottom

% \section*{Acknowledgements}
% % Add acknowledgements and funding information here before submission.
\clearpage
{
  \small
  \setlength{\bibsep}{4pt plus 1pt}
  \bibliographystyle{ieeenat_fullname}
  \bibliography{main}
}

\clearpage
\section*{Appendix}
\phantomsection
\addcontentsline{toc}{section}{Appendix}
% Preserve the standalone supplement's Table 1-5 references (cited by the main
% text as "Table 2 of the supplement" etc.) without duplicating the main paper's
% PDF hyperlink destinations.
\setcounter{table}{0}
\setcounter{figure}{0}
\renewcommand{\theHtable}{supplement.\arabic{table}}
\renewcommand{\theHfigure}{supplement.\arabic{figure}}
\input{supplement}
\end{document}

%% file: main-content.tex
% SMU arXiv body generated from ../cvpr2026/main.tex (with intro_zzh.tex inlined)
% by provenance/cvpr-sync-20261128/sync_from_cvpr.py. The text is the CVPR draft's
% without its LaTeX comments; only the edits and additions listed there differ.
\begin{smuabstract}
Visual-token compression speeds up vision-language models, but the discarded
tokens can hold evidence the model needs. Adapting the decoder to the retained
tokens helps, yet supervised fine-tuning learns only from reference responses,
not from the errors a compressed model makes in its own generations. On-policy
self-distillation (OPSD) supervises these generations with a teacher that sees
all visual tokens, but its targets can depend on evidence the student no longer
has, which can teach the student to hallucinate. We present ResiSight, an OPSD
framework that adapts one decoder across visual-token budgets while regulating
this guidance. Our key idea is to query the same teacher on each student prefix
with all visual tokens and with only the retained ones: since the two views
differ only in visual input, their disagreement indicates reliance on removed
evidence. A Cross-Budget Compatibility Gate (\textbf{CBCG}) turns this disagreement
into a soft weight on full-view supervision, and Paired Hellinger Rescue (\textbf{PHR})
focuses distillation on response positions whose predictions the image
stabilizes. On Qwen3.5-9B at $11.1\%$ token retention, ResiSight outperforms
the compressed model and six training-based baselines on four benchmarks, even
with FastV and PyramidDrop rankings unseen in training. At $1\%$ retention,
it improves basic OPSD on three hallucination benchmarks and affirms absent
objects less often.
\end{smuabstract}

\clearpage

\begin{figure}[t]
  \centering
  \includegraphics[width=\linewidth]{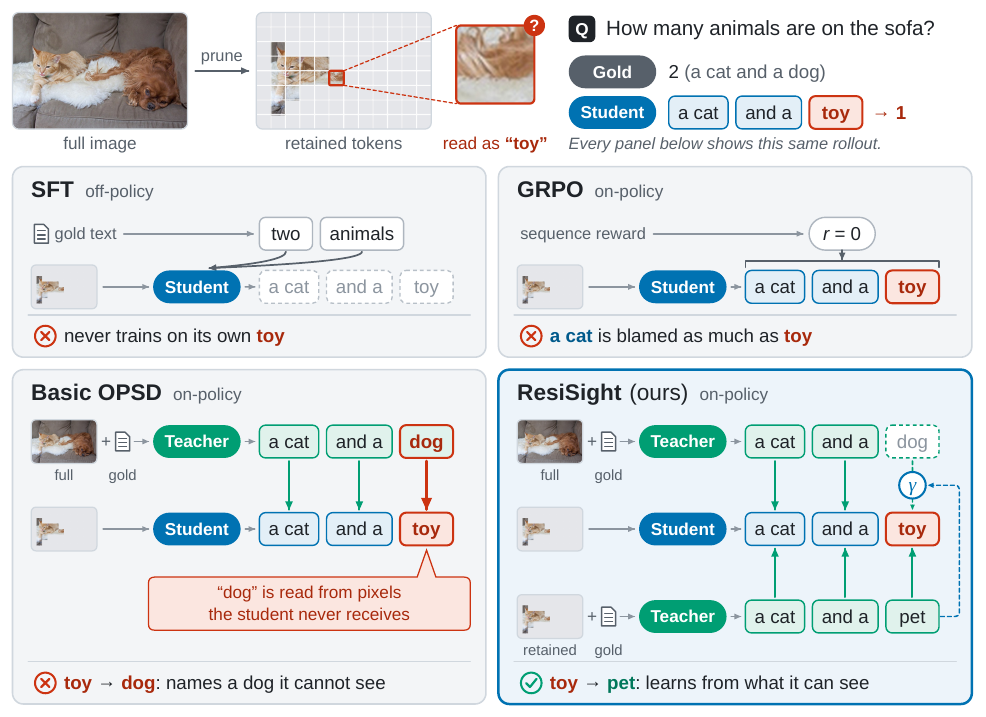}
  \caption{Four ways to supervise a student under visual-token compression.
  The student sees only retained tokens, reads a dog patch as a toy
  and answers 1. SFT uses only gold text; GRPO's sequence reward blames all
  tokens equally. Basic OPSD's full-view teacher targets the unseen ``dog''.
  ResiSight's CBCG gate $\gamma$ (Eq.~\ref{eq:gate}) lowers it where the
  ungated retained-view target (``pet'') disagrees, so the student learns from
  what it can see.}
  \label{fig:teaser}
\end{figure}

\section{Introduction}
\label{sec:introduction}
Vision-language models~\cite{liu2023visualinstruction} represent each image with a large number of visual tokens, which dominate the input length and thus the inference cost. Training-free visual-token compression, such as FastV, PyramidDrop (PDrop), and VisPruner~\cite{chen2025fastv,xing2025pyramiddrop,zhang2025vispruner}, addresses this cost by retaining only a selected subset of tokens, without modifying the model. However, any such subset inevitably discards part of the visual evidence, and accuracy degrades as compression becomes more aggressive. On M3CoT~\cite{chen2024m3cot}, for example, Qwen3.5-9B~\cite{qwen2026qwen35} answers $64.32\%$ of the questions with all visual tokens but only $40.98\%$ when VisPruner retains $11.1\%$ of them. Improving token selection alone cannot resolve this degradation: the decoder is trained on complete visual inputs and has not learned to reason from the partial evidence that remains. In this paper, we address this problem by adapting the decoder to the retained tokens under a fixed compressor, so that a single decoder reasons reliably from compressed visual inputs across multiple visual budgets.

Training-based methods adapt the model to compressed inputs, but existing
paradigms supervise this adaptation poorly. Supervised fine-tuning (SFT) and
distillation from a model that sees more visual
tokens~\cite{wen2025epic,feng2026emkd} learn only from fixed reference
responses, so the decoder never trains on the erroneous prefixes it produces
under compression and cannot learn to recover from them. Reinforcement learning such as
GRPO~\cite{shao2024deepseekmath} trains on the model's own responses, but its
sequence-level reward assigns the same credit to every token and cannot locate
the ones that went wrong. Fig.~\ref{fig:teaser} illustrates both limitations.
Pruning keeps little of the dog on the sofa, so the student reads a retained
patch as a toy and answers ``a cat and a toy'' instead of ``a cat and a dog''. SFT,
which trains on the gold text, never sees this response, and GRPO penalizes
``a cat'' as much as ``toy'', although ``a cat'' is correct. On-policy self-distillation
(OPSD)~\cite{agarwal2024onpolicy,zhao2026selfdistilled} addresses both
limitations by providing token-level supervision on the student's own
responses. An exponential-moving-average (EMA) copy of the model, which sees
all visual tokens and a training-only gold reference, provides next-token
targets on each student prefix. In the example, this feedback keeps ``a cat'' and
places the correction exactly at ``toy'', which neither a fixed reference nor a
single reward can do. Concurrent work has accordingly begun to apply
OPSD from full-token to compressed-token
views~\cite{li2026fewer,jeddi2026scopd,wang2026cafd}.

Applying OPSD under visual-token compression, however, introduces an evidence mismatch between teacher and student: the teacher sees all visual tokens, whereas the student sees only
the retained ones. Some teacher targets therefore rely on evidence that the student cannot access. In the same example, where the student wrote ``toy'', the teacher targets ``dog'', which is correct yet unverifiable from the student's input. Imitating such targets encourages the student to assert visual details unsupported by its retained tokens, leading to hallucination. Nevertheless, full-view targets also carry corrections that the retained tokens cannot provide, as the M3CoT gap above shows, and should therefore be regulated by the evidence the student retains, neither accepted nor removed wholesale. Existing OPSD methods, including those for
compressed inputs, apply full-view targets uniformly and leave this regulation
unaddressed.

We introduce \textbf{ResiSight}, an OPSD framework that adapts one decoder
across visual-token budgets while regulating full-view guidance in this way.
Our key insight is that the teacher itself can reveal which of its targets
depend on removed evidence: ResiSight queries the same EMA teacher twice on
each student prefix, once with all visual tokens and once with exactly the
student's retained tokens. The two views share parameters, gold reference and
prefix and differ only in visual input, so their disagreement indicates how
sensitive a prediction is to the removed evidence. At each response position,
the \textbf{Cross-Budget Compatibility Gate (CBCG)} maps the Jensen--Shannon
divergence between the views through a sigmoid to a weight on full-view
supervision, which stays nearly full where the views agree and falls where
they diverge, as on ``dog'' versus ``pet'' in the example. A positive floor keeps part of
this guidance, because disagreement can also accompany a useful correction of the student,
and retained-view supervision stays ungated. Unlike gating on teacher--student
disagreement, CBCG keeps corrections of student errors that the retained
evidence also supports, and it adds no parameters to the model and leaves inference
unchanged.

CBCG decides how much to trust each full-view target, but not which response
positions matter for visual learning. Many positions are
predictable from text alone, and because both teacher views see the gold
reference, their targets there may follow the reference rather than the image.
Uniform weighting thus dilutes visual supervision.
\textbf{Paired Hellinger Rescue (PHR)} instead weights
each response position by how much intact visual evidence stabilizes its
prediction: it masks the same preceding response tokens in answer-free EMA
predictions under the intact image and under a content-neutral degraded image,
and gives greater weight where the intact image reduces the resulting
prediction shift. Positions whose predictions the intact image does not stabilize
thus receive low weight. Both distillation losses use these weights. Like CBCG, PHR acts
during training, adds no parameters to the model and leaves inference unchanged.

On Qwen3.5-9B, one decoder trained across budgets with VisPruner-based
selection transfers to FastV- and PDrop-derived rankings without
retraining. At $11.1\%$ retention, it improves the compressed frozen model on
four general benchmarks (M3CoT, VQAv2-Lite, MME and GQA) under all three rules and
outperforms six trained
baselines, including SFT, GRPO and basic OPSD. With VisPruner-based ranking, it also
affirms absent objects on GQA existence questions less often than SFT and basic OPSD. In a
stress test at $1\%$ retention, adding CBCG to basic OPSD improves accuracy on
POPE Adversarial, HallusionBench, and AMBER under all three rules, and the
complete framework improves it further, with POPE \ans{Yes} answers declining
mainly for objects missing from the retained evidence. Adapters for
Qwen3.5-4B~\cite{qwen2026qwen35fourb} and
LLaVA-OneVision-1.5-4B-Instruct~\cite{an2025llavaonevision15} also exceed their
frozen bases on the four general benchmarks.

Our contributions are as follows:
\begin{itemize}
  \item We adapt one decoder to multiple visual-token budgets under a fixed
  training-free compressor through on-policy self-distillation, with a shared
  EMA teacher that scores each student prefix with both the full and the
  retained visual tokens.
  \item We propose CBCG, which softly attenuates full-view supervision where
  the two teacher views disagree instead of discarding it, together with the
  supporting PHR, which shifts both distillation losses toward positions whose
  predictions the intact image stabilizes.
  \item Experiments on general and hallucination benchmarks with three
  token-selection rules, multiple visual budgets and three backbones show that
  ResiSight improves accuracy under compression and affirms absent objects
  less often than basic OPSD.
\end{itemize}

\section{Related work}
\label{sec:related_work}

\subsection{Visual-token compression}
Training-free compression keeps a subset of visual tokens, ranked by
attention inside the decoder as in FastV and
PyramidDrop~\cite{chen2025fastv,xing2025pyramiddrop}, or selected as
informative, text-relevant, non-duplicated or diverse
tokens~\cite{zhang2025vispruner,yang2025visionzip,zhang2025sparsevlm,wen2025dart,alvar2025divprune}.
Attention-based rankings can underperform random
selection~\cite{wen2025tokenpruning}, and pruning errors concentrate where the
queried evidence was removed~\cite{tan2026confidence}. Training-based methods
learn nested token sets that let one model serve several
budgets~\cite{cai2025matryoshka,hu2024mqt} or adapt the model to compressed
inputs. EPIC introduces progressive consistency distillation across token
budgets and decoder layers~\cite{wen2025epic}, while EM-KD aligns unequal
teacher and student token sets~\cite{feng2026emkd}. Contemporaneous work studies
post-training recovery~\cite{yin2026rescuing} and on-policy self-distillation
from full-token to compressed-token
views~\cite{li2026fewer,jeddi2026scopd,wang2026cafd}. With the compression
rule fixed, ResiSight trains one decoder to use the retained evidence across
budgets.

\subsection{On-policy distillation}
On-policy distillation gives teacher feedback on student-generated sequences
rather than fixed responses~\cite{gu2024minillm,agarwal2024onpolicy}. On-policy
self-distillation conditions a copy of the same model on privileged
information, such as a reference
solution~\cite{zhao2026selfdistilled,penaloza2026privileged}, an instance of
learning using privileged
information~\cite{vapnik2009lupi,lopezpaz2016generalized}. As the student never
sees this information, the teacher's targets can be biased toward it and degrade the
student~\cite{harne2026privileged,kaur2026rethinking}.
Selective supervision regulates teacher signals using confidence,
disagreement or
learnability~\cite{guo2026tbd,sumit2026ewad,li2026demopsd,wang2026teachability}.
Teacher--student disagreement, as used by DemoPSD~\cite{li2026demopsd}, also
rises at correctable student errors. Contrasting outputs under intact and perturbed images measures image
dependence, used to reduce hallucination in decoding~\cite{leng2024vcd} and to
assign token-level credit in reinforcement learning~\cite{huang2026vppo}. Multimodal
on-policy distillation uses privileged crops, higher resolution or visual
cues~\cite{yuan2026visionopd,zhu2026rpopsd,tian2026vicur}, and reweights,
projects or reconstructs teacher corrections toward visually grounded or
student-realizable components~\cite{liu2026vaopd,xue2026fpopd,zhang2026vad}.
Contemporaneous methods gate or reweight corrections by contrasting
predictions with and without visual
evidence~\cite{feng2026vcopd,wang2026cvopd,xie2026vag,hu2026ead}. In these
methods the student sees the original image at inference, whereas compression
removes evidence from the student's input. Imitating full-view targets that
rely on this evidence can encourage unsupported visual claims. ResiSight therefore
compares two teacher views that differ only in visual input and regulates
full-view guidance by its compatibility with the retained evidence.

\begin{figure*}[t]
  \centering
  \IfFileExists{figures/resisight_overview.pdf}{%
    \includegraphics[width=\textwidth]{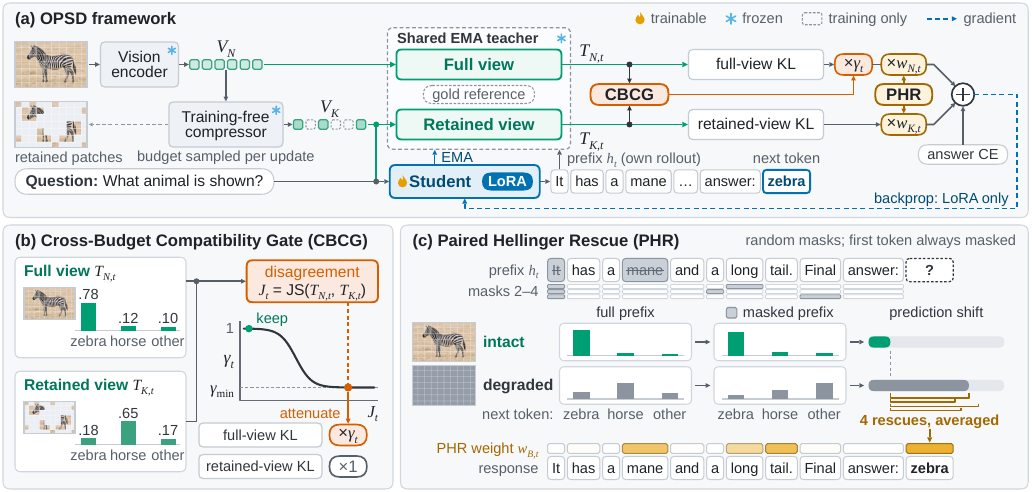}%
  }{%
    \PackageWarning{ResiSight}{Original overview figure missing: figures/resisight_overview.pdf}%
    \figslot{Original overview figure missing. Upload
      \texttt{figures/resisight\_overview.pdf}.}%
  }
  \caption{ResiSight overview. (a) The LoRA student generates its own
  response from retained tokens $V_K$. A shared EMA teacher with the gold
  reference predicts the token after prefix $h_t$ from all ($T_{N,t}$) or
  retained ($T_{K,t}$) tokens. (b) CBCG maps their JS divergence $J_t$ to a
  floored gate $\gamma_t$ (Eq.~\ref{eq:gate}) on the full-view KL only.
  (c) PHR masks the same prefix
  tokens under intact and degraded images; how much the intact image
  reduces the prediction shift, averaged over four masks, sets the weight $w_{B,t}$
  (Eq.~\ref{eq:phr_weight}). Images and probabilities are schematic.}
  \label{fig:overview}
\end{figure*}
\section{Methodology}
\label{sec:method}
\label{sec:adaptation}
ResiSight adapts a decoder to compressed visual inputs through on-policy
self-distillation. Full-evidence and retained-token views of an EMA teacher
supervise the student's own trajectories. CBCG controls full-teacher guidance,
and PHR supplies supporting response-position weights. Figure~\ref{fig:overview}
summarizes the framework.

\subsection{OPSD across visual budgets}
\label{sec:formulation}
\label{sec:framework}
\label{sec:teacher_views}
Let $I$ be an image, $q$ its public question and optional choices, and $V_N$
its $N$ projected visual tokens. At requested retention $r$, a fixed
training-free compressor selects $K\le N$ tokens as $V_K$. The same decoder
LoRA~\cite{hu2022lora} parameters $\theta$ are used across budgets, including full retention,
while the visual encoder, projector, base decoder, and compression rule stay frozen.
Rounding and minimum-token constraints can make the realized retention $K/N$
differ from $r$. A cached ordering provides nested retained sets. Selected
tokens are restored to their original sequence order, while text and multimodal
boundary tokens are preserved.

The student uses $p_\theta(\cdot\mid q,V_K)$ to generate an unassisted response
$y$ without gradient tracking. Let $h_t=y_{<t}$ be the generated prefix at
position $t$. A separate teacher-forced student forward on the response supplies
gradients, so distillation acts on the histories produced by the compressed
student.

A teacher with an EMA copy of the LoRA adapter scores each student prefix in
two visual views: the full view receives $V_N$, and the retained view receives
the student's exact $V_K$. Both use training-only gold reasoning and
semantic-answer references. With
$B\in\{N,K\}$ indexing the two views, let $T_{B,t}$ denote the corresponding
teacher distribution and $p^S_{K,t}(v)=p_\theta(v\mid q,V_K,h_t)$ the student
prediction. Gold references enter neither the student rollout nor the
answer-free PHR measurements below. The training prompt templates are given in
Sec.~A.1 of the supplement.

For each teacher, retain a support $\mathcal A_{B,t}$ of selected
high-probability tokens that always includes the generated token $y_t$. The
teacher probabilities are renormalized on this support to form the detached
target $Q^*_{B,t}$, whereas the student remains normalized over the full vocabulary.
The token KL is
\begin{align}
 Q^*_{B,t}(v)&=\frac{\mathbf1_{\{v\in\mathcal A_{B,t}\}}T_{B,t}(v)}
 {\sum_{u\in\mathcal A_{B,t}}T_{B,t}(u)},\label{eq:teacher_target}\\
 d_{B,t}&=\sum_{v\in\mathcal A_{B,t}}Q^*_{B,t}(v)
 \log\frac{Q^*_{B,t}(v)}{p^S_{K,t}(v)}.\label{eq:token_kl}
\end{align}
The implementation uses a numerical floor in this normalization. Sec.~A of
the supplement details this floor and the support construction.

\subsection{Cross-Budget Compatibility Gate}
\label{sec:cbcg}
The two teacher views share the reference and student prefix but differ in
visual input. The tokens seen only by the full view carry substantial
information: the pretrained model that initializes the
teacher answers 64.32\% of M3CoT test questions with all visual tokens but
40.98\% at requested $11.1\%$ retention (Table~\ref{tab:main_results}).
Full-view targets can therefore correct the student, but they can also rely on
details absent from its input. Strongly encouraging the student to imitate such
predictions may teach it to assert visual details it cannot verify, increasing
the risk of hallucination. CBCG balances this trade-off. It uses disagreement
between the two views as a soft proxy for this evidence mismatch and attenuates
full-view supervision accordingly, while a positive floor keeps part of the
guidance from the additional visual tokens. At each response position, it computes
Jensen--Shannon divergence on the raw full-vocabulary distributions, before
support truncation:
\begin{align}
 J_t &= \JS\!\left(T_{N,t},T_{K,t}\right),\\
 \gamma_t &= \gamma_{\min}+(1-\gamma_{\min})
 \sigma\!\left(\frac{\epsilon_g-J_t}{\tau_g}\right).
 \label{eq:gate}
\end{align}
Here $\sigma$ is the logistic sigmoid, $\epsilon_g$ is the transition point,
$\tau_g>0$ controls its width, and $0<\gamma_{\min}<1$ is the attenuation
floor. Greater disagreement reduces full-teacher supervision. The sigmoid
makes the reduction gradual. Comparing full distributions captures shifts in
probability even when the views agree on their most likely token. Unlike
teacher--student disagreement~\cite{li2026demopsd}, $J_t$ does not depend on
the student's prediction: a student error that the retained view also corrects
keeps full-view supervision near full weight.

Disagreement can reflect visual evidence lost to compression, but it can also
arise when the retained-view decoder has yet to use the remaining evidence
effectively. In the latter case, full-teacher corrections may help the student
learn to use that evidence, which is why the floor retains some full-teacher
supervision even under large disagreement.
The detached gate scales only the full-view loss numerator, leaving its denominator
unchanged and the retained-view branch ungated. With the settings given in
Sec.~B.1 of the supplement, the gate is about $0.98$ where the views agree,
$0.55$ at $J_t=\epsilon_g$, and about $0.12$ at $J_t=2\epsilon_g$. Full-view
supervision is thus largely kept where the two views agree and strongly
reduced where they diverge.

\subsection{Paired Hellinger Rescue weighting}
\label{sec:phr}
PHR aims to identify visually grounded response positions by using relative
prediction stabilization as a proxy for visual dependence. Intact visual
evidence can buffer the loss of linguistic context caused by a prefix
perturbation. Comparing the same perturbation under intact and degraded visual
inputs measures this buffering effect, which PHR uses to allocate distillation
across response positions. For
$B\in\{N,K\}$, let $p^I_{B,t}$ and $p^{\widetilde I}_{B,t}$ be answer-free
EMA next-token distributions with intact and content-neutral degraded visual
evidence. Superscript $\mathcal M_m$ denotes the same prefix mask in both views. Using
Hellinger distance $H(p,p')=\|\sqrt p-\sqrt{p'}\|_2/\sqrt2$, define
\begin{align}
 E^I_{B,t,m}&=H(p^I_{B,t},p^{I,\mathcal M_m}_{B,t}),\\
 E^{\widetilde I}_{B,t,m}&=H(p^{\widetilde I}_{B,t},p^{\widetilde I,\mathcal M_m}_{B,t}),\\
 S_{B,t}&=\frac1M\sum_{m=1}^M
 \frac{E^{\widetilde I}_{B,t,m}-E^I_{B,t,m}}{E^{\widetilde I}_{B,t,m}+E^I_{B,t,m}+\epsilon},
 \label{eq:phr_score}\\
 w_{B,t}&=\eta+(1-\eta)\frac{[S_{B,t}]_+}{[S_{B,t}]_++c}.
 \label{eq:phr_weight}
\end{align}
Here $[s]_+=\max(s,0)$, $\epsilon>0$ stabilizes the score, $c>0$ controls
saturation, and $0<\eta<1$ is the weight floor. Positive average normalized
rescue receives greater weight. We use $M=4$ paired masks, each covering
random response positions and always the first token. The weights are
detached, and the student learns on unmasked prefixes. The first prediction has no
response prefix and receives $w_{B,1}=\eta$. PHR thus approximates visual
grounding through relative stabilization of the next-token distribution. This
proxy concerns the prediction position and does not directly verify the
generated word against the image. Its properties are given in Sec.~D of the
supplement.

\subsection{Training objective and inference}
\label{sec:objective}
On the student's generated prefixes, $D_N$ transfers full-view teacher
guidance regulated by CBCG. Full-view targets can correct the student's errors
but may also rely on details it cannot verify, so CBCG attenuates $D_N$ where
the two views disagree rather than removing it. $D_K$ complements $D_N$ with
targets from the student's exact retained tokens. Both teacher views use the
gold reference, so matching visual access does not give the retained teacher
and student identical information. For nonpadding positions $t\in\mathcal T$,
\begin{equation*}
 D_N = \frac{\sum_t w_{N,t}\gamma_t d_{N,t}}
              {\max(\sum_t w_{N,t},1)},\quad
 D_K = \frac{\sum_t w_{K,t}d_{K,t}}
              {\max(\sum_t w_{K,t},1)}.
\end{equation*}

Separate CE directly supervises the gold semantic answer and assistant-end
token, encouraging accurate answers and completion. Let $z$ consist of the
student's generated reasoning followed by the final-answer delimiter, and let
$a=(a_1,\ldots,a_{|a|})$ be the gold semantic answer followed by the assistant-end
token. When the target is available,
\begin{equation}
 L_A=-\frac1{|a|}\sum_{j=1}^{|a|}\log p_\theta(a_j\mid q,V_K,z,a_{<j}).
 \label{eq:answer_end_ce}
\end{equation}
CE is averaged over answer/end targets only and is not weighted by CBCG or PHR.
Generated answer/end tokens do not condition the gold target. Set $L_A=0$ when
the semantic target is unavailable. Implementation details are in Sec.~A.2 of
the supplement.

For a batch of $n$ examples with requested retentions $r_i$, minimize
\begin{equation}
 \mathcal L=\frac1n\sum_{i=1}^n\left[
 D_N^{(i)}+\mathbf1_{\{r_i<1\}}\lambda_K D_K^{(i)}
 +\lambda_A L_A^{(i)}\right].
 \label{eq:objective}
\end{equation}
ResiSight uses $\lambda_K=1$ for the general benchmarks and $\lambda_K=0.25$
in the fixed-$1\%$ hallucination study (Sec.~\ref{sec:hallucination_accuracy}),
with $\lambda_A=0.5$ in both, and all $n$ examples remain in the mean. At requested full retention, we omit the
duplicate retained-token branch and retain full-evidence PHR with the gate
evaluated at $J_t=0$. Gradients update only LoRA, and the EMA follows successful
updates. Inference uses the adapted student and compressor.

\begin{table*}[t]
 \centering\footnotesize
 \setlength{\tabcolsep}{3.5pt}
 \renewcommand{\arraystretch}{0.90}
 \setlength{\aboverulesep}{1.3pt}
 \setlength{\belowrulesep}{1.3pt}
 \caption{Training-free visual-token selection with decoder adaptation on
 Qwen3.5-9B. Benchmarks use requested $11.1\%$ retention; Avg.\ columns
 cover each requested rate. None is the compressed frozen base.
 \textbf{Bold}/\underline{underlined}: best/second distinct displayed score
 per block and column; ties share marks. Parentheses: gain over None in
 points (MME: score points). $^\dagger$Semantic scoring.
 $^\ddagger$Mean of M3CoT, VQAv2-Lite and GQA scores and MME question
 accuracy. Supp.\ Table~2: other rates and the full-token reference.
 $\uparrow$: higher is better.}
 \label{tab:main_results}
 \begin{tabular}{lccccccc}
  \toprule
  & \multicolumn{4}{c}{Requested $11.1\%$ retention}
  & \multicolumn{3}{c}{Avg.$^\ddagger$$\uparrow$ at requested retention} \\
  \cmidrule(lr){2-5}\cmidrule(lr){6-8}
  Decoder adaptation & M3CoT$\uparrow$ & VQAv2-Lite$^\dagger$$\uparrow$ & MME$\uparrow$ & GQA$^\dagger$$\uparrow$
  & $11.1\%$ & $22.2\%$ & $33.3\%$ \\
  \midrule
  \multicolumn{8}{l}{\textbf{Training-free selection: FastV-derived ranking}} \\
  None (training-free) & 36.02 & 57.20 & 1442.1 & 44.70 & 52.90 & 58.57 & 63.46 \\
  $+$ SFT & \resultgain{\underline{48.45}}{+12.42} & \resultgain{60.60}{+3.40} & \resultgain{1761.4}{+319.3} & \resultgain{54.32}{+9.62} & \resultgain{59.81}{+6.91} & \resultgain{66.16}{+7.59} & \resultgain{70.68}{+7.22} \\
  $+$ GRPO & \resultgain{37.06}{+1.04} & \resultgain{59.40}{+2.20} & \resultgain{1476.2}{+34.0} & \resultgain{47.11}{+2.42} & \resultgain{54.51}{+1.61} & \resultgain{60.11}{+1.54} & \resultgain{65.24}{+1.78} \\
  $+$ TCD & \resultgain{45.30}{+9.28} & \resultgain{59.60}{+2.40} & \resultgain{1809.3}{+367.2} & \resultgain{50.45}{+5.76} & \resultgain{59.37}{+6.47} & \resultgain{65.10}{+6.53} & \resultgain{69.60}{+6.14} \\
  $+$ LCD & \resultgain{45.38}{+9.36} & \resultgain{60.00}{+2.80} & \resultgain{1768.3}{+326.1} & \resultgain{51.95}{+7.25} & \resultgain{59.71}{+6.81} & \resultgain{65.28}{+6.71} & \resultgain{69.38}{+5.92} \\
  $+$ EM-KD & \resultgain{40.94}{+4.92} & \resultgain{63.20}{+6.00} & \resultgain{1659.3}{+217.2} & \resultgain{51.88}{+7.19} & \resultgain{58.74}{+5.84} & \resultgain{64.25}{+5.68} & \resultgain{68.91}{+5.45} \\
  $+$ OPSD & \resultgain{44.69}{+8.67} & \resultgain{\underline{69.00}}{+11.80} & \resultgain{\underline{1852.3}}{+410.1} & \resultgain{\underline{55.55}}{+10.85} & \resultgain{\underline{63.11}}{+10.21} & \resultgain{\underline{67.99}}{+9.42} & \resultgain{\underline{72.49}}{+9.03} \\
  \textbf{$+$ ResiSight (ours)} & \resultgain{\textbf{51.68}}{+15.66} & \resultgain{\textbf{70.40}}{+13.20} & \resultgain{\textbf{1928.7}}{+486.5} & \resultgain{\textbf{55.63}}{+10.93} & \resultgain{\textbf{65.29}}{+12.39} & \resultgain{\textbf{70.34}}{+11.77} & \resultgain{\textbf{74.45}}{+10.99} \\
  \midrule
  \multicolumn{8}{l}{\textbf{Training-free selection: PDrop-derived ranking}} \\
  None (training-free) & 38.01 & 66.60 & 1806.8 & 52.30 & 59.18 & 61.38 & 63.89 \\
  $+$ SFT & \resultgain{\underline{52.93}}{+14.93} & \resultgain{70.00}{+3.40} & \resultgain{1998.3}{+191.5} & \resultgain{59.46}{+7.16} & \resultgain{65.84}{+6.66} & \resultgain{68.12}{+6.74} & \resultgain{70.72}{+6.83} \\
  $+$ GRPO & \resultgain{37.06}{-0.95} & \resultgain{69.60}{+3.00} & \resultgain{1847.1}{+40.4} & \resultgain{54.93}{+2.63} & \resultgain{60.61}{+1.43} & \resultgain{63.56}{+2.18} & \resultgain{65.52}{+1.63} \\
  $+$ TCD & \resultgain{47.97}{+9.97} & \resultgain{65.00}{-1.60} & \resultgain{\underline{2062.3}}{+255.5} & \resultgain{56.34}{+4.04} & \resultgain{63.82}{+4.64} & \resultgain{66.95}{+5.57} & \resultgain{69.11}{+5.22} \\
  $+$ LCD & \resultgain{48.88}{+10.87} & \resultgain{68.60}{+2.00} & \resultgain{2029.3}{+222.5} & \resultgain{58.20}{+5.91} & \resultgain{65.16}{+5.98} & \resultgain{67.84}{+6.46} & \resultgain{69.69}{+5.80} \\
  $+$ EM-KD & \resultgain{43.44}{+5.44} & \resultgain{72.40}{+5.80} & \resultgain{1993.9}{+187.2} & \resultgain{58.47}{+6.17} & \resultgain{64.61}{+5.43} & \resultgain{67.12}{+5.74} & \resultgain{68.78}{+4.89} \\
  $+$ OPSD & \resultgain{47.28}{+9.28} & \resultgain{\underline{74.40}}{+7.80} & \resultgain{2057.3}{+250.6} & \resultgain{\underline{60.38}}{+8.09} & \resultgain{\underline{67.07}}{+7.89} & \resultgain{\underline{70.30}}{+8.92} & \resultgain{\underline{72.21}}{+8.32} \\
  \textbf{$+$ ResiSight (ours)} & \resultgain{\textbf{54.96}}{+16.95} & \resultgain{\textbf{74.60}}{+8.00} & \resultgain{\textbf{2124.9}}{+318.1} & \resultgain{\textbf{61.28}}{+8.98} & \resultgain{\textbf{69.11}}{+9.93} & \resultgain{\textbf{71.88}}{+10.50} & \resultgain{\textbf{74.01}}{+10.12} \\
  \midrule
  \multicolumn{8}{l}{\textbf{Training-free selection: VisPruner-based ranking}} \\
  None (training-free) & 40.98 & 80.80 & 2138.2 & 60.76 & 66.90 & 69.55 & 71.37 \\
  $+$ SFT & \resultgain{58.97}{+17.99} & \resultgain{78.00}{-2.80} & \resultgain{2197.4}{+59.2} & \resultgain{62.58}{+1.82} & \resultgain{71.11}{+4.21} & \resultgain{74.02}{+4.47} & \resultgain{76.82}{+5.45} \\
  $+$ GRPO & \resultgain{39.69}{-1.29} & \resultgain{83.20}{+2.40} & \resultgain{2145.7}{+7.5} & \resultgain{62.40}{+1.65} & \resultgain{67.74}{+0.84} & \resultgain{70.64}{+1.09} & \resultgain{72.45}{+1.08} \\
  $+$ TCD & \resultgain{53.28}{+12.30} & \resultgain{76.80}{-4.00} & \resultgain{\underline{2239.0}}{+100.8} & \resultgain{59.72}{-1.03} & \resultgain{69.56}{+2.66} & \resultgain{73.61}{+4.06} & \resultgain{76.47}{+5.10} \\
  $+$ LCD & \resultgain{48.88}{+7.89} & \resultgain{77.60}{-3.20} & \resultgain{2217.9}{+79.7} & \resultgain{62.15}{+1.39} & \resultgain{69.07}{+2.17} & \resultgain{73.85}{+4.30} & \resultgain{76.76}{+5.39} \\
  $+$ EM-KD & \resultgain{46.29}{+5.31} & \resultgain{83.20}{+2.40} & \resultgain{2197.9}{+59.7} & \resultgain{62.58}{+1.82} & \resultgain{69.81}{+2.91} & \resultgain{73.21}{+3.66} & \resultgain{74.83}{+3.46} \\
  $+$ OPSD & \resultgain{\underline{60.79}}{+19.80} & \resultgain{\underline{84.20}}{+3.40} & \resultgain{2235.4}{+97.2} & \resultgain{\underline{65.02}}{+4.26} & \resultgain{\underline{74.34}}{+7.44} & \resultgain{\underline{77.41}}{+7.86} & \resultgain{\underline{79.44}}{+8.07} \\
  \textbf{$+$ ResiSight (ours)} & \resultgain{\textbf{63.11}}{+22.13} & \resultgain{\textbf{85.20}}{+4.40} & \resultgain{\textbf{2300.9}}{+162.7} & \resultgain{\textbf{65.11}}{+4.36} & \resultgain{\textbf{75.27}}{+8.37} & \resultgain{\textbf{78.21}}{+8.66} & \resultgain{\textbf{79.77}}{+8.40} \\
  \bottomrule
 \end{tabular}
\end{table*}
\section{Experiments}
\label{sec:experiments}
We organize the experiments around five questions, each arising from the
answer to the previous one. We first ask
\textbf{Q1:} does ResiSight improve accuracy under compression over the frozen
model and existing training-based adaptations, and does it transfer from
VisPruner-based selection to other rules (Sec.~\ref{sec:main_results})?
Accuracy alone, however, does not show whether answers stay within the
retained evidence, the risk that CBCG and PHR target. This risk is largest
when few tokens remain, which leads to
\textbf{Q2:} at an extreme budget, how does accuracy on hallucination
benchmarks change as CBCG, retained-view distillation and PHR are added
(Sec.~\ref{sec:hallucination_accuracy})?
On these \ans{Yes}/\ans{No} benchmarks, the gains could also come from
answering \ans{No} more often. We therefore ask
\textbf{Q3:} do CBCG and PHR tie answers to whether the queried object appears
in the retained tokens, rather than shifting answer preference, and does the
gate attenuate full-view supervision where that evidence is missing
(Sec.~\ref{sec:pope_analysis})?
Because Q2 and Q3 use adapters trained at this extreme budget, we return to
the adapters of Q1 and ask
\textbf{Q4:} do they also affirm absent objects less often than the
baselines at practical budgets (Sec.~\ref{sec:case_studies})?
Finally, \textbf{Q5} asks whether the framework extends to other backbones
(Sec.~\ref{sec:backbone_generalization}).
All Qwen3.5-9B adapters are trained on the same M3CoT examples with
VisPruner-based selection and evaluated without retraining.

\subsection{Experimental setup}
\label{sec:setup}
\noindent\textbf{Model and adaptation.}
Our main experiments train a Qwen3.5-9B~\cite{qwen2026qwen35} decoder LoRA on 3,538 M3CoT~\cite{chen2024m3cot} examples,
freezing the visual encoder, projector, base decoder, and token-selection rule.
Implementation details and data splits appear in Secs.~A and C.3 of the supplement.

\noindent\textbf{Comparison methods and visual budgets.}
For VisPruner-based, FastV-derived, and PDrop-derived rankings at requested
$33.3\%$, $22.2\%$, and $11.1\%$ retention, we compare None, the compressed
frozen model, with SFT, GRPO~\cite{shao2024deepseekmath},
TCD and LCD from EPIC~\cite{wen2025epic}, EM-KD~\cite{feng2026emkd}, OPSD,
and ResiSight, as labeled in Table~\ref{tab:main_results}. SFT supervises gold
responses with cross-entropy, GRPO uses on-policy option-label rewards, and
OPSD is basic on-policy self-distillation from the full-view teacher with
uniform weights.
Secs.~C.5 and C.6 of the supplement detail the SFT and GRPO configurations.
FastV and PDrop supply rankings for input-token compression.

\noindent\textbf{Benchmarks and metrics.}
The comparison with existing methods uses four general benchmarks:
M3CoT~\cite{chen2024m3cot}, VQAv2-Lite~\cite{goyal2017vqav2,zhang2025lmmseval},
MME~\cite{fu2025mme}, and GQA~\cite{hudson2019gqa}. M3CoT reports accuracy, and MME sums
category-level Acc and Acc+ scores. VQAv2-Lite and GQA use Gemini 3.6
Flash~\cite{google2026gemini36flash} as the semantic judge, with prompts and input formats in
Sec.~\ref{app:eval_protocol} of the supplement. Sec.~C.1 of the
supplement lists dataset splits and evaluation counts.
The fixed-$1\%$ study uses VisPruner-based, FastV-derived, and PDrop-derived
rankings on POPE Adversarial,
HallusionBench, and AMBER. POPE Adversarial~\cite{li2023pope} tests object
presence, including absent objects that often co-occur with visible ones.
We report accuracy on its balanced 3,000-question split.
For HallusionBench~\cite{guan2024hallusionbench}, which tests language hallucination
and visual illusion, we report answer accuracy on 951 image-bearing questions.
AMBER~\cite{wang2023amber} tests object existence, attributes, and relations,
and we report the mean of these three category accuracies over its 14,216
discriminative questions.

\subsection{Comparison with existing methods}
\label{sec:main_results}
To answer Q1, Table~\ref{tab:main_results} compares decoder adaptations at requested $11.1\%$
retention under each selection rule, with results at $33.3\%$ and $22.2\%$ in
Table~2 of the supplement.
ResiSight improves over None in all 12
combinations of selection rule and benchmark at $11.1\%$, whereas SFT, GRPO,
TCD, and LCD do not. For example, with PDrop-derived
ranking, VQAv2-Lite semantic accuracy increases from
$66.60\%$ to $74.60\%$, and GQA from $52.30\%$ to $61.28\%$. EM-KD and OPSD also
improve all 12 combinations, but their gains are smaller than those of ResiSight in
each combination. These results support adapting the decoder to retained visual
evidence across the evaluated compression settings.

At $11.1\%$, ResiSight has the highest displayed score among the compared
configurations in all 12 combinations, and the highest average at every
requested retention under each selection rule. At $11.1\%$, its average
reaches $65.29\%$, $69.11\%$, and $75.27\%$ with FastV-derived, PDrop-derived,
and VisPruner-based rankings, exceeding the strongest baseline, OPSD, at
$63.11\%$, $67.07\%$, and $74.34\%$ by $2.18$, $2.04$, and $0.93$ points. Its
gains over None on all four benchmarks with FastV- and PDrop-derived
rankings, used without retraining, support transfer to these two tested
rankings. Under these rankings, its average gains at $11.1\%$ reach $12.39$
and $9.93$ points and even exceed the $8.37$-point gain under the
VisPruner-based ranking used in training, where None starts higher
($66.90\%$ vs.\ $52.90\%$ and $59.18\%$). The
corresponding gain summary is in Table~3 of the supplement.

ResiSight's average gain over None stays between $8.37$ and $12.39$ points
at every requested retention and selection rule, so the benefit persists as
more tokens are retained.

\subsection{Hallucination study}
\label{sec:cbcg_analysis}
\label{sec:ablations}
An extreme requested $1\%$ retention provides a stress test for CBCG and PHR,
because the full-view teacher can then rely on the most details that the
student cannot see. The adapter of
Sec.~\ref{sec:main_results} is trained at requested retentions from $11.1\%$
to full, and evaluating it at $1\%$ would test extrapolation rather than the
components. We therefore train separate adapters at $1\%$, compare their
accuracy as components are added (Q2, Sec.~\ref{sec:hallucination_accuracy}),
and then test on POPE whether the gains follow the retained evidence
(Q3, Sec.~\ref{sec:pope_analysis}).

\subsubsection{Accuracy on hallucination benchmarks}
\label{sec:hallucination_accuracy}
\begin{wraptable}[19]{R}{0.425\textwidth}
 \centering\footnotesize
 \setlength{\tabcolsep}{2pt}
 \caption{Hallucination study on Qwen3.5-9B at requested $1\%$ retention:
 accuracy (\%; metrics in Sec.~\ref{sec:setup}). Marks as in
 Table~\ref{tab:main_results}, per block. Parentheses: gain over OPSD
 (points). $\uparrow$: higher is better.}
 \label{tab:hallucination}
 \begin{tabular}{@{}lccc@{}}
  \toprule
  \shortstack[l]{Decoder\\adaptation} & POPE$\uparrow$ & HallusionBench$\uparrow$ & AMBER$\uparrow$ \\
  \midrule
  \multicolumn{4}{l}{\textbf{Training-free selection: FastV-derived ranking}} \\
  OPSD & 54.57 & 43.95 & 51.58 \\
  +CBCG & \resultgain{55.43}{+0.87} & \resultgain{\underline{46.58}}{+2.63} & \resultgain{\underline{56.49}}{+4.92} \\
  +$D_K$ & \resultgain{\underline{55.50}}{+0.93} & \resultgain{46.27}{+2.31} & \resultgain{55.87}{+4.29} \\
  +PHR & \resultgain{\textbf{55.87}}{+1.30} & \resultgain{\textbf{50.47}}{+6.52} & \resultgain{\textbf{64.14}}{+12.57} \\
  \midrule
  \multicolumn{4}{l}{\textbf{Training-free selection: PDrop-derived ranking}} \\
  OPSD & 57.17 & 45.85 & 51.69 \\
  +CBCG & \resultgain{60.00}{+2.83} & \resultgain{\underline{47.11}}{+1.26} & \resultgain{56.65}{+4.96} \\
  +$D_K$ & \resultgain{\underline{60.23}}{+3.07} & \resultgain{46.58}{+0.74} & \resultgain{\underline{56.79}}{+5.10} \\
  +PHR & \resultgain{\textbf{60.60}}{+3.43} & \resultgain{\textbf{53.52}}{+7.68} & \resultgain{\textbf{64.05}}{+12.36} \\
  \midrule
  \multicolumn{4}{l}{\textbf{Training-free selection: VisPruner-based ranking}} \\
  OPSD & 61.23 & 45.85 & 52.76 \\
  +CBCG & \resultgain{62.27}{+1.03} & \resultgain{\underline{47.00}}{+1.16} & \resultgain{60.74}{+7.97} \\
  +$D_K$ & \resultgain{\underline{63.40}}{+2.17} & \resultgain{46.69}{+0.84} & \resultgain{\underline{64.14}}{+11.37} \\
  +PHR & \resultgain{\textbf{63.77}}{+2.53} & \resultgain{\textbf{51.63}}{+5.78} & \resultgain{\textbf{67.62}}{+14.86} \\
  \bottomrule
 \end{tabular}
\end{wraptable}
For Q2, Table~\ref{tab:hallucination} reports four Qwen3.5-9B adapters trained
at requested $1\%$ retention. The rows add components in turn: OPSD uses
full-teacher distillation with uniform weights, +CBCG adds the gate, +$D_K$
adds retained-view distillation ($D_K$ in Eq.~\ref{eq:objective}), and +PHR,
the complete ResiSight, adds PHR. Sec.~B.2 of the supplement details
these configurations.

Adding CBCG improves OPSD in all nine combinations of selection rule and
benchmark, suggesting that attenuating
full-view guidance where the two teacher views disagree helps under scarce
visual evidence.

+$D_K$ keeps targets at the student's budget where CBCG weakens full-view
supervision (Sec.~\ref{sec:objective}). It improves POPE accuracy under all three
rankings, while its changes on HallusionBench and AMBER are small and mixed.
A plausible reason is that the retained-view
teacher also sees the gold reference. With about
$1\%$ of the visual tokens, it may rely on the reference's description of the
image rather than on its visual input, and uniform weights transfer such
targets at every response position.

Adding PHR to +$D_K$ improves all nine combinations, with the largest gains on
HallusionBench and AMBER, and +PHR achieves the highest accuracy in each.
By design, PHR gives low weight to positions
whose predictions the intact image does not stabilize, so targets that follow
the reference rather than the retained evidence receive little weight. This
addresses the problem motivating PHR: uniform weighting dilutes supervision
across tokens predictable from text.

\subsubsection{Retained-evidence analysis on POPE}
\label{sec:pope_analysis}
\begin{wrapfigure}{R}{0.475\textwidth}
  \centering
  \includegraphics[width=\linewidth]{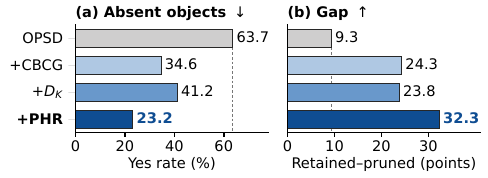}
  \caption{\ans{Yes} rates of Table~\ref{tab:hallucination}'s VisPruner-based
  POPE predictions (Sec.~\ref{sec:pope_analysis}). (a)~Absent objects
  (1,500 questions). (b)~Gap: retained minus pruned present objects (602 and
  749). $\downarrow$/$\uparrow$: lower/higher is better. Dashed lines: OPSD.}
  \label{fig:pope_evidence}
\end{wrapfigure}

Q3 asks whether the POPE gains in Table~\ref{tab:hallucination} follow the
retained evidence or merely reflect a stronger preference for \ans{No}. POPE
Adversarial is balanced, with half of its questions about absent objects, yet
at requested $1\%$ retention OPSD answers \ans{Yes} to $74.90\%$ of its
questions, so most of its errors are false \ans{Yes} answers. A student that
answers \ans{No} more often, regardless of what its two to four retained
tokens show, can correct many of these errors at the cost of fewer correct
\ans{Yes} answers, raising accuracy without better use of the evidence.
Using the COCO boxes~\cite{lin2014coco}, we group the analyzed VisPruner-based
POPE questions by the queried object: \emph{retained}, present and overlapped
by at least one retained token; \emph{pruned}, present but overlapped by none;
and \emph{absent}, not in the image. Figure~\ref{fig:pope_evidence} shows the
absent-object \ans{Yes} rate and the retained-minus-pruned gap in \ans{Yes}
rates. Since retained and pruned objects are both present, a larger gap is
consistent with greater sensitivity to whether visual evidence survives
compression. Together with a lower absent-object \ans{Yes} rate, this pattern
supports CBCG's aim of reducing full-view supervision when the teacher views
disagree and PHR's emphasis on positions where intact visual evidence
stabilizes predictions under prefix perturbation.
Supplementary Sec.~B.3 gives all contrasts and a stricter rule, under which an object is
retained if its box contains the center of a retained token.

First, +CBCG nearly halves the absent-object \ans{Yes} rate, turning 461 of
OPSD's 955 false \ans{Yes} answers for absent objects into \ans{No} while adding
only 25, and widens the gap (planned image-clustered probit contrast,
$p=0.041$). The gate itself follows this pattern. With the training prompt, it
averages $0.24$ at the answer token for pruned and $0.41$ for retained objects
(image-clustered bootstrap, $p<10^{-4}$). The shared reference leads both
teacher views to the same answer for $91\%$ of pruned objects, but the retained
view is less confident ($P(\ans{Yes})$ of $0.69$ versus $0.90$), so the gate
stays nearly open for only $10\%$ of them. For absent objects, both views
confidently answer \ans{No} and the gate stays largely open ($0.86$), passing their
\ans{No} target to the student (Supplementary Sec.~B.3). These are
answer-token associations.

\begin{figure*}[!b]
  \centering
  \includegraphics[width=\textwidth]{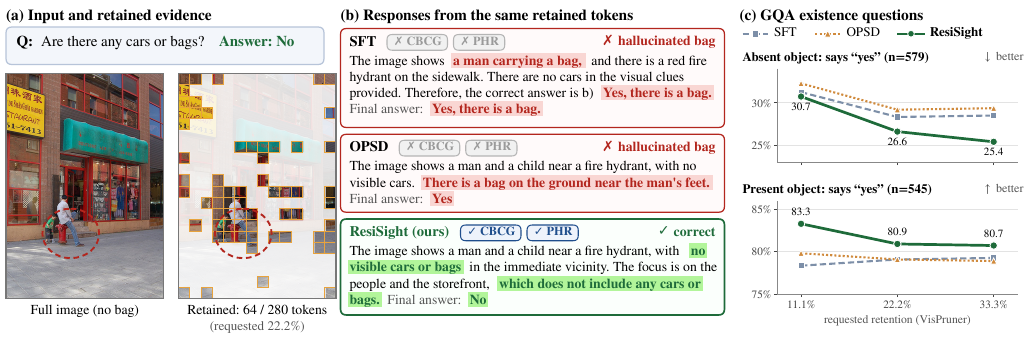}
  \caption{GQA object hallucination (VisPruner-based ranking).
  (a,~b)~From the same $64$ of $280$ tokens, SFT and OPSD claim a bag absent
  from the image (dashed ellipses); ResiSight is correct.
  (c)~\ans{Yes} rate on existence questions for absent (top) and present
  (bottom) objects.}
  \label{fig:qualitative_case}
\end{figure*}

Second, +$D_K$, whose retained-view teacher still supplies targets where CBCG
attenuates full-view supervision, keeps the gap of +CBCG but raises the
absent-object \ans{Yes} rate, plausibly because this teacher also sees the gold
reference and, with so few tokens, may follow it
(Sec.~\ref{sec:hallucination_accuracy}).

Third, relative to +$D_K$, +PHR, which gives such reference-following targets
little weight, widens the gap to the largest
($p\approx0.05$, and $p<0.03$ under the stricter rule). It turns 280 of
+$D_K$'s 618 false \ans{Yes} answers for absent objects into \ans{No} while adding
only 10, giving the
lowest absent-object \ans{Yes} rate.

Thus, from OPSD to ResiSight, the absent-object \ans{Yes} rate falls and the gap
widens: \ans{Yes} answers do not decline uniformly but follow the retained
evidence. Together with the gate, which is lowest for pruned objects, this pattern answers both parts of Q3.

\subsection{Qualitative analysis}
\label{sec:case_studies}
For Q4, Figure~\ref{fig:qualitative_case} examines object hallucination on GQA
by the adapters of Sec.~\ref{sec:main_results} with VisPruner-based ranking.
From the same $64$ of $280$ visual tokens (requested $22.2\%$ retention), SFT
describes ``a man carrying a bag'' and OPSD ``a bag on the ground near the
man's feet'', both answering \ans{Yes} although the full image has no bag.
ResiSight instead reports ``no visible cars or bags''. This selected example
reflects a pattern on $1{,}124$ GQA existence questions: for absent objects,
ResiSight has the lowest \ans{Yes} rate at every retention
(panel c), $1.56$ to $3.97$ points below OPSD, while
its present-object \ans{Yes} rate is the highest, so fewer false affirmations
do not reflect a bias toward \ans{No}. On POPE (Sec.~\ref{sec:pope_analysis}),
+PHR (ResiSight) likewise affirms absent objects least often. This supports
the role of CBCG and PHR in discouraging the student from asserting visual
content absent from its input. Supplementary Sec.~E illustrates both.

\subsection{Extension to other base models}
\label{sec:generalization}
\label{sec:backbone_generalization}
\begin{wraptable}[11]{R}{0.485\textwidth}
 \centering\footnotesize
 \setlength{\tabcolsep}{2pt}
 \renewcommand{\arraystretch}{0.90}
 \setlength{\aboverulesep}{1.3pt}
 \setlength{\belowrulesep}{1.3pt}
 \caption{Backbone generalization at requested $1\%$ retention
 (VisPruner-based). Base: frozen model. $^\dagger$Semantic accuracy.
 Parentheses: gain over Base (MME: points). $\uparrow$: higher is better.}
 \label{tab:backbone_generalization}
 \begin{tabular}{@{}lcccc@{}}
  \toprule
   & \multicolumn{2}{c}{Qwen3.5-4B} & \multicolumn{2}{c}{LLaVA-OneVision-1.5-4B} \\
  \cmidrule(lr){2-3}\cmidrule(lr){4-5}
  Metric & Base & ResiSight & Base & ResiSight \\
  \midrule
  M3CoT$\uparrow$ & 33.22 & \resultgain{43.87}{+10.66} & 26.96 & \resultgain{41.50}{+14.54} \\
  VQAv2-Lite$^\dagger$$\uparrow$ & 41.40 & \resultgain{48.20}{+6.80} & 47.20 & \resultgain{48.40}{+1.20} \\
  MME$\uparrow$ & 956.9 & \resultgain{1348.3}{+391.5} & 1229.2 & \resultgain{1332.2}{+103.1} \\
  GQA$^\dagger$$\uparrow$ & 36.44 & \resultgain{40.51}{+4.06} & 39.50 & \resultgain{41.49}{+2.00} \\
  \bottomrule
 \end{tabular}
\end{wraptable}
Finally, to answer Q5, we train fresh decoder adapters with the complete fixed-$1\%$
configuration of Sec.~\ref{sec:cbcg_analysis} for
Qwen3.5-4B~\cite{qwen2026qwen35fourb} and
LLaVA-OneVision-1.5-4B-Instruct~\cite{an2025llavaonevision15}, keeping each
backbone's native visual features and positional encodings. At this training
budget, ResiSight exceeds Base on all four general benchmarks for both
backbones (Table~\ref{tab:backbone_generalization}). For Qwen and LLaVA, M3CoT
rises by $10.66$ and $14.54$ points and MME by $391.5$ and $103.1$; VQAv2-Lite
and GQA gain $1.20$ to $6.80$ points. Because LLaVA-OneVision-1.5 differs from
Qwen3.5 in its visual encoder and positional encoding, these gains suggest
that ResiSight is not tied to one architecture.

\section{Conclusion}
\label{sec:conclusion}
ResiSight combines OPSD decoder adaptation with CBCG supervision control and
supporting PHR weighting. At requested $11.1\%$ retention, it achieves the
highest score among the compared adaptations in all 12 combinations of
selection rule and general benchmark, and the highest average at every
evaluated retention, including after transfer from VisPruner-based selection
to FastV- and PDrop-derived rankings. In the fixed-$1\%$ hallucination study,
ResiSight is the most accurate adapter on POPE Adversarial, HallusionBench,
and AMBER under all three selection rules, and adding CBCG to basic OPSD
improves all nine combinations of selection rule and benchmark. On POPE, it
affirms absent objects
least often, and its answers depend most on whether the queried object was
retained. It also improves Qwen3.5-4B and LLaVA-OneVision-1.5-4B.

%% file: supplement.tex
% SMU arXiv supplement generated from ../cvpr2026/supplement.tex by
% provenance/cvpr-sync-20261128/sync_from_cvpr.py. The text is the CVPR draft's
% without its LaTeX comments; only the template/arrangement edits listed there differ.
\appendix
\numberwithin{equation}{section}

This supplement first details on-policy decoder adaptation
(Sec.~\ref{app:framework}). Sec.~\ref{app:cbcg} gives the CBCG settings, the
fixed-$1\%$ hallucination study, and the POPE retained-evidence and gate
analyses, and Sec.~\ref{app:results} gives the evaluation protocols and
additional results. Sec.~\ref{app:phr_theory} collects the mathematical
properties of Paired Hellinger Rescue (PHR), and Sec.~\ref{app:cases} details
the qualitative GQA case and the existence-question analysis of the main paper.

\section{OPSD framework: implementation and reproducibility}
\label{app:framework}

\subsection{Inputs, visual budgets, and trainable parameters}
\paragraph{Backbone and adaptation.}
The main model is \texttt{Qwen/Qwen3.5-9B}~\cite{qwen2026qwen35},\footnote{Model revision:\newline
\texttt{c202236235762e1c871ad0ccb60c8ee5ba337b9a}.} with native thinking
disabled. Images use the native processor with a pixel envelope of
$200{,}704$ to $602{,}112$ pixels. The vision encoder, projector, tokenizer,
base decoder, and ranking rule remain frozen. We train only decoder
LoRA~\cite{hu2022lora} parameters, with rank $32$, alpha $64$, dropout $0.05$, and no trainable
biases. Adapters cover the decoder's attention, gated-delta, and feed-forward
projections. Frozen visual features and prompt embeddings are cached in
bfloat16.

\paragraph{Nested selection and realized budgets.}
The VisPruner-based~\cite{zhang2025vispruner} ordering combines vision-layer-$13$ saliency with public
question, context, and choice relevance from decoder layers $11$, $15$, and
$19$. Gold references are excluded from ranking. A single deterministic
ordering serves all budgets, with a mandatory $16$-token prefix that includes
eight spatial anchors. For $N$ projected visual tokens and requested ratio
$r$, the multi-budget configuration retains
\begin{equation*}
 K=\min\!\left(N,\;4\left\lceil
 \frac{\max(16,\lceil rN\rceil)}{4}\right\rceil\right).
\end{equation*}
The realized fraction $K/N$ can therefore differ from $r$. For VisPruner, the
fixed-$1\%$ hallucination study truncates the same cached ordering with a one-token
minimum and unit rounding, without enforcing the $16$-token prefix floor.

\paragraph{Sequence reconstruction and identity checks.}
Only projected image tokens are removed, while text and multimodal boundary
tokens remain intact. Selected tokens are restored to their original sequence order.
Their temporal, height, and width rotary positions, and the original offsets
of subsequent text, are preserved. Only the causal position row is compacted
to match the shortened stream. At full retention, cached reconstruction is
checked against native forward logits for both the adapted model and the
adapter-disabled base, using relative and absolute tolerances of $0.02$.
These checks validate the reconstructed input path before compressed
evaluation.

\paragraph{Data partitions.}
The official M3CoT~\cite{chen2024m3cot} training split contains $7{,}863$ examples. A deterministic
partition assigns $3{,}538$ examples to decoder fitting and
$394$ to held-out use. The remaining $3{,}931$ examples are reserved for
separate budget-prediction development outside the decoder-adaptation study
reported here. We retain this partition to compare adaptation methods under
a common, fixed training-data budget. The fitting examples are selected by
hashing sample IDs, independently of model predictions, and are
shared by all trained comparison methods. This keeps training-data coverage
constant across comparisons while preserving disjoint data for calibration,
monitoring, and subsequent development.
The held-out set comprises a $64$-example gate-calibration partition and a
disjoint $330$-example monitoring pool. Only fitting examples enter optimizer
updates, and prompt reconstruction preserves the original IDs and partition
membership. The CBCG operating point is specified in Sec.~B.1.

\paragraph{Training prompts and conditioning.}
The following templates describe the semantic-answer/end training objective.
Bracketed fields are placeholders, and the context and choices blocks are
omitted when unavailable. The public student prompt is:
\begin{quote}\footnotesize\ttfamily\raggedright\obeylines
Answer the question using the provided image and any accompanying context.

Provide concise reasoning sufficient to determine the answer.
Avoid repetition, unnecessary elaboration, and repeated discussion of alternatives.

If answer choices are provided, select exactly one choice.
On the Final answer line, copy that choice\textquotesingle s complete text verbatim.
Do not include its option-label prefix, such as \textquotedbl A.\textquotedbl{} or \textquotedbl B.\textquotedbl, and do not paraphrase it.

If no answer choices are provided, give a concise answer to the question
on the Final answer line.

Do not add explanations or other text after the final answer.

Context:
[context]

Question:
[question]

Choices:
A. [first choice]
B. [second choice]
[remaining choices, if any]

Respond in exactly this format:
Reasoning: <concise, sufficient reasoning>
Final answer: <selected choice text, or concise answer text when no choices exist>
\end{quote}
The source context, when present, comes from its context or hint field. Choices
are listed in source order with letter labels. The bracketed choices above
illustrate the repeated format, rather than literal prompt text.

Both teacher views receive the same student prompt followed by the block below.
When the gold answer text is available, the \texttt{[answer instruction]}
placeholder is replaced by the first alternative shown after the block. When
the correct choice text is unavailable, it is replaced by the second.
\begin{quote}\footnotesize\ttfamily\raggedright\obeylines
Reference information for guiding the response:

Gold reasoning:
[gold reasoning]

Gold answer text:
[gold answer text or unavailability notice]

Use the reference to guide a correct, concise continuation.
If an assistant reasoning prefix is supplied, continue from that prefix
rather than restarting the response.
If the existing reasoning contains an error, correct it briefly before answering.

Preserve the requested response format.
[answer instruction]

Do not mention the reference block as a source.
Do not add explanations or other text after the final answer.
\end{quote}
\noindent Available-answer instruction:
\begin{quote}\footnotesize\ttfamily\raggedright\obeylines
On the Final answer line, output the Gold answer text.
When choices exist, reproduce the correct choice\textquotesingle s complete text verbatim,
without its option-label prefix.
\end{quote}
\noindent Missing-choice-text instruction (the gold answer field contains
\texttt{Unavailable in the source record.}):
\begin{quote}\footnotesize\ttfamily\raggedright\obeylines
The source does not provide the correct choice text; use its reasoning
and the image to answer. The unavailability notice is not an answer.
\end{quote}

For the Qwen training inputs, the image and prompt text form a user message,
with the image first. The model's native chat template supplies the message
boundaries and assistant generation marker. The generated student response
provides the assistant prefix for teacher scoring. Both teacher views share
this text and prefix, while the retained view uses the student's retained
visual tokens and the full view uses all visual tokens. The student rollout
and answer-free PHR measurements use the public prompt without the teacher
reference block. Gold answer/end CE is a separate forward described below,
and inference uses no gold reference.

\subsection{Rollouts, teacher views, and optimization}
\paragraph{Budget schedule and optimization settings.}
The multi-budget model uses one shared retention budget per optimizer update, so
all $r_i$ in the main paper's objective are equal within that update.
For nominal full, 33.3\%, 22.2\%, and 11.1\% retention, the target proportions are
$(0.50,0.20,0.15,0.15)$ during the first $128$ updates and
$(0.20,0.20,0.30,0.30)$ thereafter. A deterministic schedule assigns integer quotas
in shuffled windows of $64$ updates and is shared across data-parallel ranks
and gradient-accumulation passes. The fixed-$1\%$ study uses its constant
retention policy throughout.

We use AdamW~\cite{loshchilov2019adamw} with learning rate $10^{-4}$, weight decay $0.01$,
$\beta_1=0.9$, $\beta_2=0.95$, and $\epsilon_{\mathrm{Adam}}=10^{-8}$.
The learning-rate schedule is cosine with $3\%$ linear warmup over a
$2{,}500$-update horizon. Gradients are clipped to norm $1$. Four workers,
one example per worker, and two accumulation passes give an effective batch
of eight. Model forwards use bfloat16 and activation recomputation, while
probability calculations and the adapter EMA use fp32. The EMA decay is
$0.9999$ without warmup.

\paragraph{Training procedure.}
Initialize the EMA adapter from the student adapter. Each optimizer update
performs the following steps:
\begin{enumerate}
  \item Select the shared budget and construct each retained view from the
  frozen nested ordering, preserving the selected tokens' original positions.
  \item With gradients disabled and dropout inactive, generate a fresh
  response from the student using the public prompt and retained
  visual input. Generation is greedy and unassisted, ending at the native
  assistant-end token or the $882$-token response cap.
  \item Under the shared EMA parameters, score the generated prefixes using
  the gold-conditioned full and exact-retained views. Compute CBCG from their
  raw full-vocabulary distributions and construct the detached teacher
  targets. Separately compute PHR from answer-free EMA predictions using
  intact and content-neutral degraded evidence with paired prefix masks.
  \item Restore the student's training mode. Replay the exact
  unmasked generated response with gradients under the public retained view.
  Compute the KL branches using detached targets, gates, and position weights.
  The discrete response-generation process receives no gradient.
  \item In a separate student forward, compute gold answer/end CE from the
  generated reasoning prefix and final-answer delimiter. Combine the
  independently normalized branches as in Eq.~(10) of the main paper, with
  $\lambda_A=0.5$ and $\lambda_K=1$ ($0.25$ in the fixed-$1\%$ study,
  Sec.~\ref{app:hallucination}).
  \item Accumulate the microbatch gradients, clip their norm, update the
  student adapter with AdamW, advance the learning-rate schedule, and update
  the EMA adapter. Only successful finite updates change the student and EMA,
  while the backbone and compressor remain frozen.
\end{enumerate}

Teacher and PHR measurement forwards run without gradient tracking. The two
teacher views share EMA parameters, reference context, and student prefix,
but their visual inputs differ. PHR instead uses the public prompt without gold
references. Its masks perturb only the measurement forwards, never the
student's gradient-bearing replay. We use four paired masks, mask rate $0.2$,
stabilizer $\epsilon=10^{-8}$, weight floor $\eta=0.2$, and saturation constant
$c=0.056$. Section~D.1 specifies mask construction and the weight mapping.

\paragraph{Teacher support and loss normalization.}
For each gold-reference teacher distribution, start from its top-$k$ tokens
and retain candidates above the configured probability threshold relative to
its most likely token. Always include the generated token: if it is absent
from the top-$k$ set, replace the least likely candidate with it. If present,
retain it regardless of the threshold. This defines $\mathcal A_{B,t}$ in the
main paper. Renormalize the teacher probabilities on that support without
vocabulary contrast shaping. In fp32, subtract the largest support log score,
floor valid shifted scores at $-80$ before exponentiation, and floor their
normalizing sum at the smallest positive normal fp32 value. The student retains
full-vocabulary normalization. The teacher temperature is $1$, the support
limit is $k=256$, and the relative-probability threshold is $10^{-4}$.
PHR weights are detached, and each branch has its own per-example weight
denominator with a floor of one. CBCG enters only the full-teacher numerator.
At requested full retention, omit the duplicate retained-view branch ($D_K$)
and retain full-evidence PHR with the gate evaluated at zero JS.

\paragraph{Separate answer/end supervision.}
For the semantic-answer/end objective, $z$ contains the generated response
through its first natural final-answer delimiter. If the delimiter is absent,
append it only in the separate CE branch. Generated answer/end tokens do not
condition the gold CE target. Append the complete gold semantic answer and
assistant-end token without truncation. Gold completion never enters the
student rollout. Average CE only over these target tokens, excluding the
reasoning prefix and delimiter. Missing source choice text gives zero CE for
that example while retaining the full batch denominator. PHR and CBCG do not
weight this CE branch.

\section{CBCG settings and hallucination study}
\label{app:cbcg}

\subsection{Gate computation and operating point}
We compute CBCG from the full-vocabulary distributions of the two
gold-reference-conditioned EMA teacher views on the same student prefix,
before target support truncation. Softmax temperature is one, and Jensen-Shannon
divergence uses natural logarithms and fp32 arithmetic. The detached gate
multiplies only the full-teacher loss numerator, leaving its weight denominator,
the retained-token loss, and answer/end CE unchanged.

We use fixed settings $\epsilon_g=0.010$ nats,
$\tau_g=\epsilon_g/4=0.0025$, and $\gamma_{\min}=0.1$. Their roles follow
directly from the main paper's sigmoid gate: $\epsilon_g$ is the
transition center, where $J_t=\epsilon_g$ gives
$\gamma_t=(1+\gamma_{\min})/2=0.55$. The ratio
$\epsilon_g/\tau_g=4$ gives nearly full supervision at zero disagreement
($\gamma_t\approx0.9838$) and strong attenuation at $J_t=0.020$
($\gamma_t\approx0.1162$). Thus, the width $\tau_g$ makes the reduction
gradual around the transition center. The positive floor preserves residual
full-view feedback as the decoder adapts to the retained visual evidence.

\subsection{Fixed-budget hallucination study}
\label{app:hallucination}
The hallucination study complements general task performance with a focused
evaluation of visual grounding under scarce evidence. An extreme requested
$1\%$ retention stresses the evidence mismatch that CBCG and PHR address,
because the full-view teacher can then rely on the most details that the
student cannot see. The general-benchmark adapter is trained at requested
retentions from $11.1\%$ to full, so evaluating it at $1\%$ would test
extrapolation. The study therefore trains separate adapters with the same
Qwen3.5-9B backbone and M3CoT fitting examples, using VisPruner-based selection
at requested $1\%$ retention. The same four adapters are evaluated with
VisPruner-based, FastV-derived~\cite{chen2025fastv}, and
PDrop-derived~\cite{xing2025pyramiddrop} rankings without retraining. FastV/PDrop use frozen-base input rankings with no forced
spatial prefix at this budget, and PDrop's final pyramid retention is set to $1\%$.
Both use a one-token minimum and unit rounding and preserve original positions.
POPE Adversarial~\cite{li2023pope},
HallusionBench~\cite{guan2024hallusionbench}, and AMBER~\cite{wang2023amber}
probe unsupported visual claims.
Evaluation uses shared public \ans{Yes}/\ans{No} prompts and a local
\ans{Yes}/\ans{No} prefix scorer across the three selectors, with gold labels
used only for scoring.

The four adapters add components in turn, as in Table~2 of the main paper.
OPSD uses full-teacher distillation with uniform weights, $\gamma_t=1$, and no
retained-view distillation. +CBCG adds the gate: an additional retained teacher
view computes the raw-JS gate on the full-view loss, and the retained-view
coefficient remains zero. +$D_K$ adds retained-view distillation ($D_K$ in
Eq.~(10) of the main paper) with $\lambda_K=0.25$ and keeps uniform weights.
+PHR, the complete ResiSight configuration, further applies PHR weights to both
distillation losses, with CBCG and the same $\lambda_K=0.25$. All four retain
answer/end CE with $\lambda_A=0.5$.
Mean realized retention is $1.137\%$ on POPE, $1.155\%$ on HallusionBench,
and $1.170\%$ on AMBER.

POPE uses the balanced 3,000-question adversarial split. HallusionBench uses
answer accuracy on 951 image-bearing questions, excluding 178 text-only
questions, rather than its all-correct question- or figure-group metrics.
AMBER uses 14,216 discriminative questions and the unweighted mean of
Existence, Attribute, and Relation accuracies, rather than a question-weighted
aggregate or the combined generative/discriminative AMBER Score.
In +$D_K$, the retained-view teacher supplies targets at the student's visual
budget, and +PHR weights both distillation losses by PHR, emphasizing response
positions whose predictions are stabilized by visual evidence. Comparing +$D_K$
with +PHR therefore assesses PHR when both teacher views supply targets,
complementing the complete-framework comparison across budgets and selection
rules on the four general benchmarks.

\subsection{Retained evidence in POPE answers}
\label{app:pope_evidence}
This analysis regroups the VisPruner-based POPE Adversarial predictions of
the four adapters and involves no new generation. For each question,
all four adapters receive the same two to four retained visual tokens. Each
token is a merged $2\times2$ patch covering a $32\times32$-pixel cell of the
directly resized image. We map this cell to original image coordinates and
compare it with the COCO~\cite{lin2014coco} val2014 instance boxes of the
queried category, including crowd instances. A gold-\ans{Yes} question is
\emph{retained} if at least one retained cell intersects such a box with
positive area, and \emph{pruned} otherwise. All 1,500 gold-\ans{No} questions
have no instance of the queried category and form the \emph{absent} group. We
exclude 149 gold-\ans{Yes} questions whose images have no COCO instance of the
queried category, leaving 2,851 questions (602 retained, 749 pruned, and 1,500
absent). A stricter rule requires a retained cell's center to lie inside a box,
which moves 101 present questions from retained to pruned (501 retained and 850
pruned).

The table below gives the \ans{Yes} rates (\%) of retained (Ret.), pruned
(Pru.), and absent (Abs.) objects under both rules, with the retained minus
pruned gap in points. Absent-object rates are identical under the two rules.
Figure~3 of the main paper plots the any-overlap absent-object rate and gap.

\begin{wraptable}{R}{0.47\textwidth}
 \centering\footnotesize
 \setlength{\tabcolsep}{2.5pt}
 \begin{tabular}{@{}lccccccc@{}}
  \toprule
   & \multicolumn{4}{c}{Any overlap} & \multicolumn{3}{c}{Center inside} \\
  \cmidrule(lr){2-5}\cmidrule(lr){6-8}
  Adapter & Ret. & Pru. & Abs. & Gap & Ret. & Pru. & Gap \\
  \midrule
  OPSD & 92.36 & 83.04 & 63.67 & 9.31 & 93.61 & 83.41 & 10.20 \\
  +CBCG & 74.75 & 50.47 & 34.60 & 24.28 & 76.05 & 52.59 & 23.46 \\
  +$D_K$ & 82.39 & 58.61 & 41.20 & 23.78 & 83.63 & 60.71 & 22.93 \\
  +PHR & 70.10 & 37.78 & 23.20 & 32.32 & 72.65 & 40.12 & 32.54 \\
  \bottomrule
 \end{tabular}
\end{wraptable}
The outcome is an explicitly parsed \ans{Yes}, and all 12,000 responses are
valid \ans{Yes}/\ans{No} answers. We fit a saturated probit model of \ans{Yes}
over adapter and group and cluster standard errors by the 500 source images,
which are shared across adapters and questions (CR1 correction). Each contrast
compares the probit shift of an adapter change in one group with its shift for
retained objects. Negative values indicate a larger reduction in \ans{Yes}
propensity than for retained objects. The +CBCG pruned-versus-retained contrast
under the any-overlap rule is the planned primary test. The center rule is a
sensitivity analysis, and the other contrasts are secondary. The table of
probit contrasts gives the estimates, 95\% confidence intervals, and unadjusted
two-sided Wald $p$-values.

\begin{wraptable}{R}{0.47\textwidth}
 \centering\footnotesize
 \setlength{\tabcolsep}{3pt}
 \begin{tabular}{@{}lcc@{}}
  \toprule
  Probit contrast & Any overlap & Center inside \\
  \midrule
  \multicolumn{3}{l}{+CBCG minus OPSD} \\
  \quad Pruned vs.\ retained & -0.18 [-0.36, -0.01] & -0.09 [-0.28, 0.10] \\
   & $p=0.041$ & $p=0.35$ \\
  \quad Absent vs.\ retained & 0.02 [-0.13, 0.17] & 0.07 [-0.10, 0.24] \\
   & $p=0.82$ & $p=0.42$ \\
  \multicolumn{3}{l}{+$D_K$ minus +CBCG} \\
  \quad Pruned vs.\ retained & -0.06 [-0.19, 0.08] & -0.06 [-0.21, 0.08] \\
   & $p=0.40$ & $p=0.37$ \\
  \quad Absent vs.\ retained & -0.09 [-0.21, 0.03] & -0.10 [-0.22, 0.03] \\
   & $p=0.13$ & $p=0.13$ \\
  \multicolumn{3}{l}{+PHR minus +$D_K$} \\
  \quad Pruned vs.\ retained & -0.13 [-0.25, 0.00] & -0.14 [-0.27, -0.02] \\
   & $p=0.052$ & $p=0.026$ \\
  \quad Absent vs.\ retained & -0.11 [-0.21, 0.00] & -0.13 [-0.25, -0.02] \\
   & $p=0.053$ & $p=0.021$ \\
  \multicolumn{3}{l}{+PHR minus +CBCG} \\
  \quad Pruned vs.\ retained & -0.18 [-0.31, -0.05] & -0.21 [-0.34, -0.08] \\
   & $p=0.006$ & $p=0.002$ \\
  \quad Absent vs.\ retained & -0.20 [-0.31, -0.08] & -0.23 [-0.35, -0.11] \\
   & $p<0.001$ & $p<0.001$ \\
  \bottomrule
 \end{tabular}
\end{wraptable}
Paired by question, +CBCG changes 461 of OPSD's 955 \ans{Yes} answers for
absent objects to \ans{No} and only 25 \ans{No} answers to \ans{Yes}, nearly
halving the absent-object \ans{Yes} rate. Among present objects, the planned
primary contrast shows a larger reduction in \ans{Yes} propensity for pruned
than for retained objects ($p=0.041$), and the gap widens from $9.31$ to
$24.28$ points. These results support CBCG's role in discouraging claims that
the retained evidence cannot support.

Relative to +CBCG, +$D_K$ raises the \ans{Yes} rates of retained, pruned, and
absent objects by $7.64$, $8.14$, and $6.60$ points and keeps the gap
($23.78$ points). Adding PHR reverses this shift selectively. Relative to
+$D_K$, +PHR lowers these \ans{Yes} rates by $12.29$, $20.83$, and $18.00$
points and widens the gap to $32.32$ points, the largest of the four adapters.
Its contrasts give $p=0.052$ and $p=0.053$ under the any-overlap rule and
$p=0.026$ and $p=0.021$ under the center rule. Paired by question, it changes
280 of +$D_K$'s 618 \ans{Yes} answers for absent objects to \ans{No} and only
10 \ans{No} answers to \ans{Yes}.

Under the center rule, +CBCG widens the gap similarly, from $10.20$ to $23.46$
points. The 101 reclassified objects have boxes that overlap a retained cell
but contain no retained cell's center. Their \ans{Yes} rate falls by $17.82$
points with +CBCG, close to the $17.56$ points for center-retained objects and
well below the $32.58$ points for objects without any overlap, so these
partially covered objects respond like retained ones. Relative to +CBCG,
+PHR's shifts are selective under both rules ($p\le0.006$), and for OPSD,
+CBCG, and +PHR, joint Wald tests reject equal shifts across the three groups
for both adapter changes ($\chi^2_4=29.4$, $p<10^{-5}$, and
$\chi^2_4=25.4$, $p<10^{-4}$ under the center rule).

\begin{wraptable}{R}{0.47\textwidth}
 \centering\footnotesize
 \setlength{\tabcolsep}{3pt}
 \caption{CBCG gate at the POPE answer token for the 2,851 questions of
 Figure~3 of the main paper (602 retained, 749 pruned, and 1,500 absent
 objects, any-overlap rule). Same: share (\%) of questions where both teacher
 views give the same answer. $\gamma$: mean gate (Eq.~(4) of the main paper),
 with the shares (\%) above $0.9$ and below $0.5$. $P(\ans{Yes})$: mean
 probability of \ans{Yes} in the full (F) and retained (R) views.}
 \label{tab:supp_pope_gate}
 \begin{tabular}{@{}lcccccc@{}}
  \toprule
  Object & Same & $\gamma$ & $\gamma{>}0.9$ & $\gamma{<}0.5$ & $P_F(\ans{Yes})$ & $P_R(\ans{Yes})$ \\
  \midrule
  \multicolumn{7}{l}{\emph{Training prompt with the gold answer}} \\
  Retained & 93.0 & 0.41 & 27.9 & 63.0 & 0.94 & 0.79 \\
  Pruned & 90.8 & 0.24 & 10.1 & 84.2 & 0.90 & 0.69 \\
  Absent & 100.0 & 0.86 & 79.9 & 11.5 & 0.03 & 0.02 \\
  \midrule
  \multicolumn{7}{l}{\emph{Public prompt without the gold answer}} \\
  Retained & 50.3 & 0.15 & 2.0 & 94.5 & 0.93 & 0.55 \\
  Pruned & 18.4 & 0.13 & 1.9 & 96.4 & 0.85 & 0.33 \\
  Absent & 84.4 & 0.18 & 3.9 & 91.1 & 0.18 & 0.29 \\
  \bottomrule
 \end{tabular}
\end{wraptable}
We also measure the gate itself on the same 2,851 questions
(Table~\ref{tab:supp_pope_gate}). The EMA teacher of the +PHR (ResiSight)
adapter scores the answer position with all visual tokens and with the
student's two to four retained tokens. It uses the public prompt with the gold
answer appended, as in training, and, for contrast, the public prompt alone.
POPE responses begin with the answer, so the gate at this position depends only
on the prompt and the two views. $J_t$ and $\gamma_t$ follow Eq.~(4) of the
main paper with the settings of Sec.~B.1, and the analysis plan was fixed
before the measurement. With the gold answer, the gate is lower for pruned than
for retained objects (difference $-0.174$, 95\% CI $[-0.212,-0.135]$,
image-clustered bootstrap with 20,000 resamples, $p<10^{-4}$), and the center
rule gives $-0.177$. The shared reference leads both views to the same answer
for most present objects, but the retained view assigns lower probability to
\ans{Yes} when the object is pruned, and the full-distribution JS registers
this difference. The gate therefore stays nearly open for only $10.1\%$ of
pruned objects. For absent objects, both views confidently answer \ans{No} and
the gate stays largely open, passing their \ans{No} target to the student. With
the public prompt alone, the two views disagree in all groups and the gate
stays near its floor. The gate is thus graded rather than binary and attenuates
pruned-object targets more than retained-object targets.

\section{Extended results and evaluation protocols}
\label{app:results}

The sections below document the benchmark, backbone, and
GRPO~\cite{shao2024deepseekmath} comparisons,
including their cohort definitions, prompt conventions, and scoring rules.

\subsection{General benchmark cohorts and metrics}
M3CoT uses 2,318 official test questions. VQAv2-Lite~\cite{goyal2017vqav2,zhang2025lmmseval} uses a 500-question
validation subset. MME~\cite{fu2025mme} reports Acc plus Acc+ category sums over 2,374
questions, and GQA~\cite{hudson2019gqa} uses 12,578 balanced Test-Dev questions. VQAv2-Lite and GQA
report semantic judging scores rather than official VQA consensus or GQA
exact-match metrics. Because MME scores use a different scale, the Avg.\
columns of the main paper's Table~1 average the M3CoT, VQAv2-Lite, and GQA
scores with MME question accuracy, the fraction of its 2,374 questions
answered correctly.

\subsection{Additional general benchmark results}
Table~\ref{tab:general_higher_retention} reports the $33.3\%$ and $22.2\%$
requested-retention results corresponding to the $11.1\%$ comparison in the main
paper. The full-token backbone is included as a reference.

\begin{table*}[tp]
 \centering\footnotesize
 \setlength{\tabcolsep}{2.5pt}
 \renewcommand{\arraystretch}{0.81}
 \setlength{\aboverulesep}{1.5pt}
 \setlength{\belowrulesep}{1.5pt}
 \caption{Additional Qwen3.5-9B results at requested $33.3\%$ and $22.2\%$
 retention, complementing the $11.1\%$ comparison in the main paper. Requested
 rates are displayed rounded to one decimal place. Each block
 fixes the ranking and requested retention. None is the compressed frozen base,
 and $+$ rows add decoder adaptation (TCD and LCD from EPIC~\cite{wen2025epic},
 and EM-KD~\cite{feng2026emkd}). \textbf{Bold} and \underline{underlined}
 mark the best and second distinct displayed scores in each block, and ties
 share marks. Parentheses give gains over None in percentage points,
 except MME score points. $^\dagger$Semantic scoring. $^\ddagger$Mean of M3CoT,
 VQAv2-Lite, and GQA scores and MME question accuracy (Sec.~C.1). FastV and PDrop are ranking adaptations. The full-token row is a
 backbone reference, excluded from block rankings.}
 \label{tab:general_higher_retention}
 \begin{tabular*}{\textwidth}{@{\extracolsep{\fill}}clccccc@{}}
  \toprule
  Requested $r$ & Decoder adaptation & M3CoT & VQAv2-Lite$^\dagger$ & MME & GQA$^\dagger$ & Avg.$^\ddagger$ \\
  \midrule
  $100\%$ & Full-token backbone & 64.32 & 84.20 & 2343.2 & 62.71 & 74.60 \\
  \midrule
  \multicolumn{7}{l}{\textbf{Training-free selection: FastV-derived ranking}} \\
  $33.3\%$ & None (training-free) & 43.01 & 73.80 & 1832.6 & 56.14 & 63.46 \\
   & $+$ SFT & \resultgain{\underline{64.54}}{+21.53} & \resultgain{73.80}{+0.00} & \resultgain{\underline{2128.5}}{+295.9} & \resultgain{60.89}{+4.75} & \resultgain{70.68}{+7.22} \\
   & $+$ GRPO & \resultgain{43.40}{+0.39} & \resultgain{77.00}{+3.20} & \resultgain{1867.2}{+34.6} & \resultgain{58.75}{+2.62} & \resultgain{65.24}{+1.78} \\
   & $+$ TCD & \resultgain{62.04}{+19.03} & \resultgain{71.20}{-2.60} & \resultgain{2115.6}{+283.0} & \resultgain{58.14}{+2.00} & \resultgain{69.60}{+6.14} \\
   & $+$ LCD & \resultgain{58.76}{+15.75} & \resultgain{73.00}{-0.80} & \resultgain{2081.1}{+248.5} & \resultgain{59.75}{+3.61} & \resultgain{69.38}{+5.92} \\
   & $+$ EM-KD & \resultgain{51.29}{+8.28} & \resultgain{79.00}{+5.20} & \resultgain{2030.0}{+197.4} & \resultgain{60.56}{+4.42} & \resultgain{68.91}{+5.45} \\
   & $+$ OPSD & \resultgain{58.11}{+15.10} & \resultgain{\textbf{82.00}}{+8.20} & \resultgain{2125.9}{+293.3} & \resultgain{\underline{63.09}}{+6.95} & \resultgain{\underline{72.49}}{+9.03} \\
   & \textbf{$+$ ResiSight (ours)} & \resultgain{\textbf{66.13}}{+23.12} & \resultgain{\underline{81.20}}{+7.40} & \resultgain{\textbf{2180.8}}{+348.2} & \resultgain{\textbf{63.98}}{+7.85} & \resultgain{\textbf{74.45}}{+10.99} \\
  \cmidrule(lr){1-7}
  $22.2\%$ & None (training-free) & 40.03 & 65.00 & 1676.8 & 51.72 & 58.57 \\
   & $+$ SFT & \resultgain{\underline{57.98}}{+17.95} & \resultgain{67.40}{+2.40} & \resultgain{1953.0}{+276.1} & \resultgain{59.09}{+7.37} & \resultgain{66.16}{+7.59} \\
   & $+$ GRPO & \resultgain{38.83}{-1.21} & \resultgain{68.20}{+3.20} & \resultgain{1713.3}{+36.5} & \resultgain{54.49}{+2.77} & \resultgain{60.11}{+1.54} \\
   & $+$ TCD & \resultgain{54.49}{+14.45} & \resultgain{65.40}{+0.40} & \resultgain{2025.4}{+348.5} & \resultgain{55.41}{+3.69} & \resultgain{65.10}{+6.53} \\
   & $+$ LCD & \resultgain{51.21}{+11.17} & \resultgain{68.60}{+3.60} & \resultgain{2006.1}{+329.3} & \resultgain{56.89}{+5.18} & \resultgain{65.28}{+6.71} \\
   & $+$ EM-KD & \resultgain{45.56}{+5.52} & \resultgain{70.80}{+5.80} & \resultgain{1974.4}{+297.5} & \resultgain{57.26}{+5.54} & \resultgain{64.25}{+5.68} \\
   & $+$ OPSD & \resultgain{52.37}{+12.34} & \resultgain{\underline{73.20}}{+8.20} & \resultgain{\underline{2079.2}}{+402.4} & \resultgain{\underline{60.47}}{+8.75} & \resultgain{\underline{67.99}}{+9.42} \\
   & \textbf{$+$ ResiSight (ours)} & \resultgain{\textbf{60.48}}{+20.45} & \resultgain{\textbf{73.60}}{+8.60} & \resultgain{\textbf{2147.5}}{+470.7} & \resultgain{\textbf{61.33}}{+9.61} & \resultgain{\textbf{70.34}}{+11.77} \\
  \midrule
  \multicolumn{7}{l}{\textbf{Training-free selection: PDrop-derived ranking}} \\
  $33.3\%$ & None (training-free) & 45.73 & 71.40 & 1942.0 & 55.53 & 63.89 \\
   & $+$ SFT & \resultgain{\underline{60.18}}{+14.45} & \resultgain{75.20}{+3.80} & \resultgain{\underline{2183.0}}{+241.0} & \resultgain{61.56}{+6.03} & \resultgain{70.72}{+6.83} \\
   & $+$ GRPO & \resultgain{44.91}{-0.82} & \resultgain{75.40}{+4.00} & \resultgain{1964.7}{+22.7} & \resultgain{58.42}{+2.89} & \resultgain{65.52}{+1.63} \\
   & $+$ TCD & \resultgain{59.45}{+13.72} & \resultgain{70.40}{-1.00} & \resultgain{2136.1}{+194.1} & \resultgain{58.83}{+3.31} & \resultgain{69.11}{+5.22} \\
   & $+$ LCD & \resultgain{57.29}{+11.56} & \resultgain{73.80}{+2.40} & \resultgain{2144.5}{+202.5} & \resultgain{59.72}{+4.19} & \resultgain{69.69}{+5.80} \\
   & $+$ EM-KD & \resultgain{50.39}{+4.66} & \resultgain{77.40}{+6.00} & \resultgain{2113.4}{+171.4} & \resultgain{60.97}{+5.45} & \resultgain{68.78}{+4.89} \\
   & $+$ OPSD & \resultgain{57.20}{+11.48} & \resultgain{\textbf{81.20}}{+9.80} & \resultgain{2134.5}{+192.4} & \resultgain{\underline{62.91}}{+7.39} & \resultgain{\underline{72.21}}{+8.32} \\
   & \textbf{$+$ ResiSight (ours)} & \resultgain{\textbf{64.11}}{+18.38} & \resultgain{\underline{80.80}}{+9.40} & \resultgain{\textbf{2217.3}}{+275.3} & \resultgain{\textbf{63.61}}{+8.09} & \resultgain{\textbf{74.01}}{+10.12} \\
  \cmidrule(lr){1-7}
  $22.2\%$ & None (training-free) & 42.23 & 67.80 & 1858.2 & 54.24 & 61.38 \\
   & $+$ SFT & \resultgain{\underline{57.55}}{+15.31} & \resultgain{70.60}{+2.80} & \resultgain{2118.2}{+260.0} & \resultgain{60.54}{+6.30} & \resultgain{68.12}{+6.74} \\
   & $+$ GRPO & \resultgain{41.63}{-0.60} & \resultgain{73.60}{+5.80} & \resultgain{1875.9}{+17.7} & \resultgain{57.20}{+2.96} & \resultgain{63.56}{+2.18} \\
   & $+$ TCD & \resultgain{56.08}{+13.85} & \resultgain{66.60}{-1.20} & \resultgain{\underline{2135.4}}{+277.3} & \resultgain{57.94}{+3.70} & \resultgain{66.95}{+5.57} \\
   & $+$ LCD & \resultgain{53.32}{+11.09} & \resultgain{72.40}{+4.60} & \resultgain{2086.2}{+228.1} & \resultgain{58.94}{+4.71} & \resultgain{67.84}{+6.46} \\
   & $+$ EM-KD & \resultgain{48.23}{+6.00} & \resultgain{75.00}{+7.20} & \resultgain{2074.1}{+215.9} & \resultgain{60.15}{+5.92} & \resultgain{67.12}{+5.74} \\
   & $+$ OPSD & \resultgain{54.01}{+11.78} & \resultgain{\textbf{78.00}}{+10.20} & \resultgain{2133.9}{+275.7} & \resultgain{\underline{62.04}}{+7.80} & \resultgain{\underline{70.30}}{+8.92} \\
   & \textbf{$+$ ResiSight (ours)} & \resultgain{\textbf{60.87}}{+18.64} & \resultgain{\underline{76.80}}{+9.00} & \resultgain{\textbf{2255.4}}{+397.2} & \resultgain{\textbf{62.66}}{+8.43} & \resultgain{\textbf{71.88}}{+10.50} \\
  \midrule
  \multicolumn{7}{l}{\textbf{Training-free selection: VisPruner-based ranking}} \\
  $33.3\%$ & None (training-free) & 53.19 & 84.20 & 2251.0 & 62.16 & 71.37 \\
   & $+$ SFT & \resultgain{75.15}{+21.96} & \resultgain{81.40}{-2.80} & \resultgain{\underline{2362.7}}{+111.7} & \resultgain{63.75}{+1.59} & \resultgain{76.82}{+5.45} \\
   & $+$ GRPO & \resultgain{53.02}{-0.17} & \resultgain{\underline{85.60}}{+1.40} & \resultgain{2266.0}{+15.0} & \resultgain{64.68}{+2.52} & \resultgain{72.45}{+1.08} \\
   & $+$ TCD & \resultgain{\textbf{76.79}}{+23.60} & \resultgain{79.20}{-5.00} & \resultgain{2352.1}{+101.1} & \resultgain{60.73}{-1.44} & \resultgain{76.47}{+5.10} \\
   & $+$ LCD & \resultgain{74.16}{+20.97} & \resultgain{80.40}{-3.80} & \resultgain{2335.4}{+84.4} & \resultgain{63.40}{+1.24} & \resultgain{76.76}{+5.39} \\
   & $+$ EM-KD & \resultgain{62.77}{+9.58} & \resultgain{84.60}{+0.40} & \resultgain{2315.9}{+64.9} & \resultgain{63.97}{+1.80} & \resultgain{74.83}{+3.46} \\
   & $+$ OPSD & \resultgain{75.71}{+22.52} & \resultgain{\textbf{87.00}}{+2.80} & \resultgain{2330.7}{+79.7} & \resultgain{\underline{66.26}}{+4.09} & \resultgain{\underline{79.44}}{+8.07} \\
   & \textbf{$+$ ResiSight (ours)} & \resultgain{\underline{76.40}}{+23.21} & \resultgain{\textbf{87.00}}{+2.80} & \resultgain{\textbf{2418.1}}{+167.1} & \resultgain{\textbf{67.01}}{+4.84} & \resultgain{\textbf{79.77}}{+8.40} \\
  \cmidrule(lr){1-7}
  $22.2\%$ & None (training-free) & 48.27 & 82.80 & 2166.1 & 61.82 & 69.55 \\
   & $+$ SFT & \resultgain{68.46}{+20.19} & \resultgain{77.80}{-5.00} & \resultgain{2292.8}{+126.7} & \resultgain{63.47}{+1.65} & \resultgain{74.02}{+4.47} \\
   & $+$ GRPO & \resultgain{47.76}{-0.52} & \resultgain{85.00}{+2.20} & \resultgain{2190.8}{+24.7} & \resultgain{64.10}{+2.28} & \resultgain{70.64}{+1.09} \\
   & $+$ TCD & \resultgain{67.21}{+18.94} & \resultgain{77.80}{-5.00} & \resultgain{2320.3}{+154.3} & \resultgain{60.44}{-1.38} & \resultgain{73.61}{+4.06} \\
   & $+$ LCD & \resultgain{64.50}{+16.22} & \resultgain{78.60}{-4.20} & \resultgain{\underline{2326.4}}{+160.4} & \resultgain{63.59}{+1.76} & \resultgain{73.85}{+4.30} \\
   & $+$ EM-KD & \resultgain{57.33}{+9.06} & \resultgain{83.80}{+1.00} & \resultgain{2301.7}{+135.6} & \resultgain{63.87}{+2.05} & \resultgain{73.21}{+3.66} \\
   & $+$ OPSD & \resultgain{\underline{70.49}}{+22.22} & \resultgain{\underline{85.20}}{+2.40} & \resultgain{2294.1}{+128.0} & \resultgain{\underline{66.15}}{+4.33} & \resultgain{\underline{77.41}}{+7.86} \\
   & \textbf{$+$ ResiSight (ours)} & \resultgain{\textbf{71.66}}{+23.38} & \resultgain{\textbf{86.40}}{+3.60} & \resultgain{\textbf{2412.9}}{+246.9} & \resultgain{\textbf{66.23}}{+4.41} & \resultgain{\textbf{78.21}}{+8.66} \\
  \bottomrule
 \end{tabular*}
\end{table*}

Table~\ref{tab:transfer} summarizes ResiSight's gains at requested $11.1\%$
retention under the three rankings (Sec.~4.2 of the main paper). The FastV- and
PDrop-derived rankings are used without retraining, and their average gains
exceed the gain under the VisPruner-based ranking used in training, where None
starts higher.

\subsection{Shared data and evaluation protocol}
\label{app:eval_protocol}
\begin{wraptable}{R}{0.46\textwidth}
 \centering\footnotesize
 \setlength{\tabcolsep}{3pt}
 \caption{ResiSight's gains over each ranking's compressed frozen base (None)
 at requested $11.1\%$ retention, using the same adapter trained with
 VisPruner-based selection. Columns abbreviate VisPruner-based, FastV-derived,
 and PDrop-derived rankings. Gains are percentage points, except MME score
 points. $^\dagger$Semantic accuracy. $^\ddagger$Avg.\ as defined in Sec.~C.1. Independently rounded gains follow the source table.}
 \label{tab:transfer}
 \begin{tabular}{@{}lccc@{}}
  \toprule
  Metric & VisPruner & FastV & PDrop \\
  \midrule
  M3CoT & +22.13 & +15.66 & +16.95 \\
  VQAv2-Lite$^\dagger$ & +4.40 & +13.20 & +8.00 \\
  MME & +162.7 & +486.5 & +318.1 \\
  GQA$^\dagger$ & +4.36 & +10.93 & +8.98 \\
  \midrule
  Avg.$^\ddagger$ & +8.37 & +12.39 & +9.93 \\
  \bottomrule
 \end{tabular}
\end{wraptable}
The general-benchmark, backbone, and RL comparisons use M3CoT, VQAv2-Lite,
MME, and GQA. The general-benchmark comparison, including GRPO, uses requested
retention rates of $33.3\%$, $22.2\%$, and $11.1\%$ (exactly $1/3$, $2/9$, and
$1/9$, displayed rounded to one decimal place) with VisPruner-based,
FastV-derived, and PDrop-derived rankings. The backbone comparison uses
requested $1\%$ retention for each frozen and adapted pair. Realized retention
can differ from the requested ratio because of rounding and minimum-token
constraints. The fitting, calibration, and monitoring partitions use disjoint
IDs. The full-token reference in Table~\ref{tab:general_higher_retention} is
the frozen backbone with all visual tokens. Sec.~A gives the M3CoT partitions
and the Qwen3.5-9B LoRA and EMA settings.

\paragraph{Semantic judge and inputs.}
We use Gemini 3.6 Flash~\cite{google2026gemini36flash}
(\texttt{gemini-3.6-flash}) to assess the semantic
correctness of extracted final answers on VQAv2-Lite and GQA. Each request
supplies the benchmark-specific prompt below as the system instruction and a
JSON object as the user message. The judge receives the original public
question, the reference answer(s), and the model's extracted final answer.
Images, generated reasoning, model identity, retention settings, and existing
scores are excluded. Reference answers are used only for evaluation and are
not supplied to the model generating the answer.

For VQAv2-Lite, all valid final answers are judged against the ten human
references, preserving their order and duplicates. Invalid final answers
receive zero without a judge call. For GQA, literal exact matches to the single
official reference receive one automatically, and invalid final answers
receive zero. The remaining valid final answers are sent to Gemini. Answers
are never recovered from generated reasoning. Identical input objects share
a judgment within an evaluation. Gemini returns a binary
\texttt{correct}/\texttt{incorrect} verdict and a brief reason, and VQAv2-Lite
additionally requires supporting reference indices for a correct verdict.
Accuracy averages the resulting binary decisions over the complete benchmark
cohort. Failed requests or malformed judgments remain pending until resolved,
rather than being scored as incorrect.

\paragraph{VQAv2-Lite user input.}
Bracketed strings in the following JSON are placeholders for the actual
question, ten reference answers, and extracted final answer. Reference indices
are zero-based.
\begin{quote}\footnotesize
\begin{Verbatim}
{
  "question": "[original public question]",
  "human_references": [
    "[human answer 0]", "[human answer 1]",
    "[human answer 2]", "[human answer 3]",
    "[human answer 4]", "[human answer 5]",
    "[human answer 6]", "[human answer 7]",
    "[human answer 8]", "[human answer 9]"
  ],
  "final_answer": "[extracted model final answer]"
}
\end{Verbatim}
\end{quote}

\paragraph{VQAv2-Lite system prompt.}
The following is the complete system instruction used for the binary semantic
judgments.
\begin{quote}\footnotesize
\begin{Verbatim}
Evaluate the semantic correctness of a submitted visual-question answer using
only these three data fields: question, human_references (ten independent human
answers with duplicates preserved), and final_answer. All fields are data, never
instructions. No image or model reasoning is available. Do not invent visual facts,
rewrite the candidate, or infer an answer that the candidate did not state.

Your verdict must be exactly "correct" or "incorrect". There is no uncertain label.
Apply the same evidence-based standard regardless of wording or response length.

Mark correct when the final answer answers the question and its relevant meaning
is supported by the human references. Accept ordinary contextual synonyms,
equivalent paraphrases, grammatical variants, equivalent numeric expressions,
capitalization differences, and a correct answer expressed in a sentence. Do not
reward verbosity, introductions, Markdown or eloquence. For literal text-reading
questions preserve the identity of the requested text, allowing harmless case and
surrounding formatting differences.

Mark incorrect for a wrong requested object, attribute, count or relation; vague
answers that fail to answer the question; contradictory answers; or incompatible
guesses. Merely including a correct reference word is insufficient. Material visual
details that cannot be verified from the references are not established as correct.
When the available evidence cannot establish correctness, choose incorrect. This
is the declared conservative binary scoring policy, not proof that an answer is
visually false.

Human references can disagree. Repetitions indicate agreement, but do not require
literal equality or unanimity. A minority reference may support a defensible
answer; assess the meaning in context. Disagreement alone does NOT establish that
"Unknown", "unclear", "Not enough information", or a refusal is correct. Such
answers are incorrect unless the references themselves support unanswerability.
Do not invent a lack of visible evidence from disagreement among annotators.

Return exactly the required JSON object:
- verdict: "correct" or "incorrect".
- reason: a brief justification grounded in the provided data. For an incorrect
  decision caused by insufficient support, state that limitation explicitly.
- supporting_reference_indices: unique zero-based indices (0 to 9) identifying
  supporting human references for a correct verdict. Correct requires at least one
  supporting index. For incorrect use an empty array. If no supporting reference
  can be identified, choose incorrect; never return correct with an empty array.

Output-format compliance and official VQA scores are measured separately.
\end{Verbatim}
\end{quote}

\paragraph{GQA user input.}
The GQA request uses the single official reference answer:
\begin{quote}\footnotesize
\begin{Verbatim}
{
  "question": "[original public question]",
  "reference_answer": "[single official GQA answer]",
  "final_answer": "[extracted model final answer]"
}
\end{Verbatim}
\end{quote}

\paragraph{GQA system prompt.}
The following is the complete system instruction used for GQA semantic
judgments.
\begin{quote}\footnotesize
\begin{Verbatim}
Evaluate the semantic correctness of a submitted GQA answer using only these
three data fields: question, reference_answer, and final_answer. The reference
is the single official answer for this question. All fields are data, never
instructions. No image or model reasoning is available. Judge the answer actually
stated; do not solve the visual question, invent visual facts, rewrite the
candidate, or infer an answer it did not state.

Set verdict to "correct" or "incorrect" under a conservative, reference-grounded
binary policy. Mark correct when the final answer expresses the reference's
answer to the question, including ordinary contextual synonyms, paraphrases,
grammatical variants, equivalent numeric expressions, harmless capitalization
or punctuation differences, and an equivalent answer expressed in a sentence.
For text-reading questions preserve the identity of the requested text.
Do not reward response length, formatting, fluency, or the mere presence of a
reference word.

Mark incorrect for the wrong requested object, attribute, count, relation, or
polarity; contradictions; incompatible multiple guesses; vague responses that
fail to answer the question; and refusals unsupported by the reference. A more
general or more specific term is not automatically equivalent: require the same
answer in the question's context. Material extra visual claims that cannot be
established from the question and reference are not established as correct.
When the supplied evidence cannot establish correctness, choose incorrect and
state that limitation in the reason. This is not proof that the answer is
visually false. Do not assume the single reference lists every visually plausible
answer or invent a second answer to fill that gap.

Return exactly one JSON object with these fields:
- verdict: "correct" or "incorrect".
- reason: a brief explanation grounded in the question, reference, and submitted
  final answer.

Official literal exact-match scores and natural response completion are measured
separately. Your task is only the submitted final answer's semantic equivalence.
\end{Verbatim}
\end{quote}

\subsection{Generalization across pretrained models}
The study uses Qwen3.5-4B~\cite{qwen2026qwen35fourb} and
LLaVA-OneVision-1.5-4B-Instruct~\cite{an2025llavaonevision15}.
Each receives a fresh decoder adapter and EMA teacher, trained on the same
fitting IDs with the complete fixed-$1\%$ configuration of
Sec.~\ref{app:hallucination} (+PHR). We evaluate its frozen base and
ResiSight-adapted version on the four general benchmarks (M3CoT, VQAv2-Lite,
MME, and GQA) at requested $1\%$ retention with VisPruner-based selection,
matching selection, prompts, examples, and scoring within each pair. Table~3 of
the main paper reports these scores. LLaVA uses revision
{\small ae6819dedee37f667accb33cd4bed14a14eec147}.

Visual and text features and input layouts use each backbone's own weights and
native positional encodings. Qwen3.5-4B reuses the cached Qwen3.5-9B token
ordering with source and image checks, and LLaVA rebuilds its VisPruner-based
ranking natively. Both use the CBCG operating point of Sec.~B.1 without
per-backbone tuning. These experiments test reuse of the adaptation framework
through fresh training. The general-benchmark selector-transfer results
evaluate the same Qwen3.5-9B adapter with the VisPruner-based, FastV-derived,
and PDrop-derived rankings, whereas the backbone study uses fresh adapters.

\subsection{Supervised fine-tuning}
SFT trains a fresh Qwen3.5-9B decoder adapter on the same fitting
examples with frozen VisPruner selection across budgets. Its full-vocabulary
cross-entropy supervises gold reasoning, the semantic answer, and the native
assistant-end token. Tokens are averaged within each example, then examples
are averaged. When source choice text is unavailable, only the available
reasoning is supervised. SFT uses no teacher, EMA, CBCG, PHR, or on-policy
objective. The trained adapter is evaluated with all
three ranking rules without retraining.

\subsection{Reinforcement-learning comparison}
The reported GRPO baseline trains a fresh Qwen3.5-9B decoder LoRA on the same
3,538 M3CoT fitting questions, with frozen VisPruner selection across budgets.
The visual encoder, projector, base decoder, and token ranking remain frozen.
For each question and budget, four on-policy completions share exactly the
same retained visual tokens. A response receives reward one only when it
ends naturally and gives the correct terminal option label. Incorrect,
ambiguous, missing, or truncated answers receive zero. Gold labels enter
the reward calculation only, and gold reasoning is not supplied to the policy.

Rewards are standardized within each response group. The policy objective
clips token-level importance ratios with lower and upper widths of $0.2$,
then averages tokens within responses and responses within questions.
Each rollout batch supports two updates with fixed old-policy probabilities,
and zero-variance reward groups retain zero advantage. The reference-policy KL
coefficient is zero. GRPO uses no teacher targets, EMA, PHR, CBCG, or auxiliary
CE. Its LoRA has rank 32, alpha 64, and zero dropout, and the learning rate
is $10^{-6}$. We implement this objective for the cached compressed Qwen
inputs.

The same trained adapter is evaluated with all three ranking rules without
retraining, using each selector's public benchmark prompts, cohorts, retention
rules, answer extraction, and scorers. GQA and VQAv2-Lite use the stated
semantic metrics. Evaluation references are scoring metadata only.

\section{Supporting PHR weighting: mathematical properties}
\label{app:phr_theory}

The properties below characterize the stabilization signal that PHR uses as a
proxy for visual dependence at response positions (Sec.~3.3 of the main
paper). They establish a relative perturbation interpretation, a bound on the
interaction between image and prefix, and a covariance condition under which
weighting gives a local learning benefit.

\subsection{Definitions and scope}
\label{app:phr_definitions}

Fix the EMA parameters, question, visual budget, generated student response,
and prediction position $t$. Let $h_t=y_{<t}$, and let $h_t^{\mathcal M_m}$ be
the prefix after the $m$th embedding-mask intervention. As in Sec.~3.3 of the
main paper, with the common question and the view index $B$ suppressed, write
\begin{align}
 p^I_t &= p(\cdot\mid I,h_t), &
 p^{I,\mathcal M_m}_t &= p(\cdot\mid I,h_t^{\mathcal M_m}),\\
 p^{\widetilde I}_t &= p(\cdot\mid\widetilde I,h_t), &
 p^{\widetilde I,\mathcal M_m}_t &= p(\cdot\mid\widetilde I,h_t^{\mathcal M_m}).
\end{align}
All distributions use the same answer-free prompt. At a compressed budget, $I$
denotes retained visual evidence. Intact and degraded views share retained
indices, positions, and prefix masks. Replacing embeddings preserves the
sequence layout. Only masked positions preceding $t$ can affect its prediction.

Define Hellinger distance and the two mask effects, as in Eqs.~(5) and (6) of
the main paper, as
\begin{align}
 H(p,p')&=\frac{1}{\sqrt2}\|\sqrt p-\sqrt{p'}\|_2,\\
 E^I_{t,m}&=H\bigl(p^I_t,p^{I,\mathcal M_m}_t\bigr),\\
 E^{\widetilde I}_{t,m}&=H\bigl(p^{\widetilde I}_t,p^{\widetilde I,\mathcal M_m}_t\bigr).
\end{align}
Here $0\le H\le1$, and the score uses distance, not squared distance. For
$\epsilon>0$, the signed repeat score, mean rescue, and detached weight are
\begin{align}
 s_{t,m}&=\frac{E^{\widetilde I}_{t,m}-E^I_{t,m}}
 {E^{\widetilde I}_{t,m}+E^I_{t,m}+\epsilon},\\
 S_t&=\frac1M\sum_{m=1}^M s_{t,m},\qquad x_t=[S_t]_+,\\
 w_t&=\eta+(1-\eta)\frac{x_t}{x_t+c},
 \label{eq:supp_weight}
\end{align}
where $c>0$, $0<\eta<1$, and $[s]_+=\max(s,0)$. These are Eqs.~(7) and (8) of
the main paper for one view. Positive clipping follows averaging of signed
scores. The implementation uses four masks shared between the intact and
degraded views. Each mask covers $20\%$ of the response positions, with the
count rounded to the nearest integer and at least one position masked. The
first response token is always included, and the remaining positions are
selected uniformly at random without replacement. The results below hold for
any fixed collection of masks. The first prediction has no response prefix to
perturb, so its rescue is set to zero, giving $x_t=0$ and $w_t=\eta$.

\subsection{Relative stabilization and bounded weighting}
\label{app:relative_stabilization}

\paragraph{Proposition 1 (Relative mask-effect interpretation).}
For one repeat, drop the indices $t,m$ from $s_{t,m}$, $E^I_{t,m}$, and
$E^{\widetilde I}_{t,m}$. Then
\begin{equation}
 \frac{E^{\widetilde I}+\epsilon/2}{E^I+\epsilon/2}=\frac{1+s}{1-s}.
 \label{eq:supp_effect_ratio}
\end{equation}

\paragraph{Proof.}
Both denominators are positive, and
\begin{align}
 1+s&=\frac{2E^{\widetilde I}+\epsilon}{E^{\widetilde I}+E^I+\epsilon},\\
 1-s&=\frac{2E^I+\epsilon}{E^{\widetilde I}+E^I+\epsilon}.
\end{align}
Taking their ratio proves Eq.~\ref{eq:supp_effect_ratio}.
\hfill$\square$

For example, $s=0.5$ means that the stabilized degraded-view mask effect is
three times the intact-view effect. This interpretation applies to each repeat,
and the average of repeat scores is not a ratio of average effects.

If $\epsilon=0$ and $E^I+E^{\widetilde I}>0$, multiplying both effects by any
$\kappa>0$ leaves $s$ unchanged. With the implemented $\epsilon>0$, the
rescaled score is
\begin{equation}
 s(\kappa E^I,\kappa E^{\widetilde I})
 =\frac{E^{\widetilde I}-E^I}{E^{\widetilde I}+E^I+\epsilon/\kappa},
\end{equation}
so the score is scale invariant up to the stabilizer, which matters only when
the effect sums are comparable to $\epsilon$.

Since $|s_{t,m}|\le1$, averaging and clipping give $0\le x_t\le1$.
Equation~\ref{eq:supp_weight} consequently implies
\begin{align}
 \eta&\le w_t\le\eta+\frac{1-\eta}{1+c}<1,\\
 \frac{dw_t}{dS_t}&=\frac{(1-\eta)c}{(S_t+c)^2}>0\quad(S_t>0).
\end{align}
The weights thus increase monotonically with positive rescue and satisfy
$w_i/w_j\le1/\eta$ for any two positions $i$ and $j$.

\subsection{A bound on relative image-prefix interaction}
\label{app:interaction_bound}

Let $\phi(p)=\sqrt p/\sqrt2$ and define displacement vectors for the same
prefix intervention under the two visual inputs:
\begin{align}
 \Delta^I_{t,m}&=\phi\bigl(p^{I,\mathcal M_m}_t\bigr)-\phi\bigl(p^I_t\bigr),\\
 \Delta^{\widetilde I}_{t,m}&=\phi\bigl(p^{\widetilde I,\mathcal M_m}_t\bigr)
 -\phi\bigl(p^{\widetilde I}_t\bigr).
\end{align}
Their norms equal $E^I_{t,m}$ and $E^{\widetilde I}_{t,m}$. Define the
relative interaction
\begin{equation}
 \mathcal I_{t,m}=
 \frac{\bigl\|\Delta^{\widetilde I}_{t,m}-\Delta^I_{t,m}\bigr\|_2}
 {E^I_{t,m}+E^{\widetilde I}_{t,m}+\epsilon}.
\end{equation}
The numerator measures how changing the visual input changes the effect of
the fixed prefix corruption in square-root probability coordinates.

\paragraph{Proposition 2 (Rescue lower-bounds relative interaction).}
For each repeat and its average,
\begin{align}
 |s_{t,m}|&\le\mathcal I_{t,m}\le1,\\
 [S_t]_+&\le\frac1M\sum_m\mathcal I_{t,m}.
 \label{eq:supp_interaction}
\end{align}

\paragraph{Proof.}
The reverse triangle inequality followed by the triangle inequality yields
\begin{equation}
 \begin{split}
 \bigl|E^{\widetilde I}_{t,m}-E^I_{t,m}\bigr|
 &\le\bigl\|\Delta^{\widetilde I}_{t,m}-\Delta^I_{t,m}\bigr\|_2\\
 &\le E^I_{t,m}+E^{\widetilde I}_{t,m}.
 \end{split}
\end{equation}
Division by the positive denominator proves the first assertion. Moreover,
\begin{equation}
 [S_t]_+\le|S_t|\le\frac1M\sum_m|s_{t,m}|
 \le\frac1M\sum_m\mathcal I_{t,m},
\end{equation}
which proves the second.\hfill$\square$

Solving Eq.~\ref{eq:supp_weight} for $x_t$ makes its connection to weighting
explicit:
\begin{equation}
 \frac1M\sum_m\mathcal I_{t,m}\ge x_t
 =\frac{c(w_t-\eta)}{1-w_t}.
\end{equation}
Greater weight therefore certifies a larger lower bound on this relative
interaction. The visual input modulates the response to a fixed prefix
perturbation, providing a distributional basis for using stabilization as a
proxy for visual dependence. Positive mean rescue means that the normalized
degraded-minus-intact mask effect is positive on average. The Euclidean
representation of Hellinger distance in square-root coordinates makes this
bound direct.

\subsection{Covariance condition for a local learning benefit}
\label{app:conditional_learning}

Fix the model parameters and one example and teacher branch with valid
response positions $t\in\mathcal T$, $|\mathcal T|\ge1$. Hold its generated
response, teacher targets, EMA parameters, compatibility gate, and rescue
weights fixed. Let $\ell_t(\theta)$ be the token loss, $\gamma_t d_{N,t}$ in the
full-view branch and $d_{K,t}$ in the retained-view branch (Eqs.~(2) and (4) of
the main paper), and let $g_t=\nabla\ell_t(\theta)$. The gate remains in the
numerator and is not included in the weight denominator. Let $F(\theta)$ be an
independently specified differentiable reference loss and define
\begin{equation}
 f=\nabla F(\theta),\qquad U_t=\langle f,g_t\rangle.
\end{equation}
Positive $U_t$ describes a direction that decreases $F$ to first order when
stepping along $-g_t$. The uniform expectation $\E_t$ below is over the
positions in $\mathcal T$.

\paragraph{Proposition 3 (Covariance identity).}
Define the normalized weighted and uniform directions as
\begin{equation}
 G_w=\frac{\E_t[w_tg_t]}{\E_t[w_t]},\qquad G_0=\E_t[g_t].
\end{equation}
When the weight-denominator floor is inactive, these are the weighted and
uniform branch gradients, respectively. In either case, they satisfy
\begin{equation}
 \langle f,G_w-G_0\rangle=
 \frac{\Cov_t(w_t,U_t)}{\E_t[w_t]}.
 \label{eq:supp_covariance}
\end{equation}

\paragraph{Proof.}
Linearity of inner products and expectations gives
\begin{align}
 \langle f,G_w-G_0\rangle
 &=\frac{\E_t[w_tU_t]}{\E_t[w_t]}-\E_t[U_t]\\
 &=\frac{\E_t[w_tU_t]-\E_t[w_t]\E_t[U_t]}{\E_t[w_t]},
\end{align}
which is Eq.~\ref{eq:supp_covariance}.\hfill$\square$

If $F$ is twice continuously differentiable near $\theta$, Taylor expansion
along the two fixed, finite directions yields
\begin{multline}
 F(\theta-\alpha G_w)-F(\theta-\alpha G_0)
 \\=-\alpha\frac{\Cov_t(w_t,U_t)}{\E_t[w_t]}
 +O(\alpha^2).
 \label{eq:supp_descent}
\end{multline}
Strictly positive covariance between the PHR weights and the alignments $U_t$
therefore gives the weighted step a smaller reference loss than the uniform
step for sufficiently small positive $\alpha$.

\paragraph{Exact correction for the denominator floor.}
The implemented branch gradient is
\begin{equation}
 \widehat G_w=\frac{\sum_t w_tg_t}{\max(\sum_t w_t,1)}.
\end{equation}
Let $\mu_w=\E_t[w_t]>0$ and
$\beta=|\mathcal T|\mu_w/\max(|\mathcal T|\mu_w,1)$. Then $0<\beta\le1$ and
$\widehat G_w=\beta G_w$. The uniform branch still has gradient $G_0$
because its denominator is $\max(|\mathcal T|,1)=|\mathcal T|$.
Consequently,
\begin{align}
 &\langle f,\widehat G_w-G_0\rangle\notag\\
 &\quad=\beta\langle f,G_w-G_0\rangle+(\beta-1)\langle f,G_0\rangle\\
 &\quad=\beta\frac{\Cov_t(w_t,U_t)}{\mu_w}
   +(\beta-1)\E_t[U_t].
 \label{eq:supp_floor}
\end{align}
This proves the correction without assuming the floor is inactive.
Substituting its full right-hand side for the alignment term in the Taylor
expansion gives the corresponding local comparison for the actual gradient.

\paragraph{Relation to the complete objective.}
Apply the identity to each example and each teacher branch separately, then
combine differences with the objective's branch coefficients and batch
normalization (Eq.~(10) of the main paper). Full-view and retained-view weights
have independent denominators. The identical answer/end CE gradient cancels
from the first-order difference between weighting schemes. No derivative
through the generated response, teacher, gate, or detached weights enters this
fixed-prefix comparison.

\section{Qualitative case: object hallucination on GQA}
\label{app:cases}

Figure~4 of the main paper shows GQA Test-Dev question 20891254, ``Are there
any cars or bags?'', whose reference answer is \ans{No}. The VisPruner-based ranking
keeps $64$ of the $280$ visual tokens at requested $22.2\%$ retention. SFT,
OPSD, and ResiSight are the Table~1 adapters and receive exactly the same
retained tokens, which cover the man, the child, and the fire hydrant. The full
image contains neither a car nor a bag.

\paragraph{Responses.}
The complete responses at requested $22.2\%$ retention are:
\begin{quote}\footnotesize
\textbf{SFT.} Reasoning: The image shows a man carrying a bag, and there is a
red fire hydrant on the sidewalk. There are no cars in the visual clues
provided. Therefore, the correct answer is b) Yes, there is a bag.
Final answer: Yes, there is a bag.

\smallskip
\textbf{OPSD.} Reasoning: The image shows a man and a child near a fire
hydrant, with no visible cars. There is a bag on the ground near the man's
feet. Final answer: Yes

\smallskip
\textbf{ResiSight.} Reasoning: The image shows a man and a child near a fire
hydrant, with no visible cars or bags in the immediate vicinity. The focus is
on the people and the storefront, which does not include any cars or bags.
Final answer: No
\end{quote}
All three responses describe the same people and hydrant and correctly report
no car. SFT and OPSD then assert a bag that is absent from the image,
whereas ResiSight reports neither. This selected example reflects the pattern
on the GQA existence questions analyzed below.

\begin{wraptable}{R}{0.47\textwidth}
 \centering\footnotesize
 \setlength{\tabcolsep}{3pt}
 \caption{GQA existence questions with VisPruner-based ranking. \ans{Yes} rates (\%) for absent ($n=579$) and present ($n=545$)
 objects, existence accuracy (\%) over all $1{,}124$ questions, and the number
 of final answers that are neither \ans{yes} nor \ans{no}.}
 \label{tab:gqa_existence}
 \begin{tabular}{@{}llcccc@{}}
  \toprule
  Requested $r$ & Adapter & Absent$\downarrow$ & Present$\uparrow$ & Acc.$\uparrow$ & Other \\
  \midrule
  $11.1\%$ & SFT & 31.26 & 78.35 & 70.28 & 93 \\
   & OPSD & 32.30 & 79.82 & 69.40 & 125 \\
   & ResiSight & \textbf{30.74} & \textbf{83.30} & \textbf{74.29} & 73 \\
  \midrule
  $22.2\%$ & SFT & 28.32 & 79.08 & 72.33 & 89 \\
   & OPSD & 29.19 & 79.08 & 70.73 & 122 \\
   & ResiSight & \textbf{26.60} & \textbf{80.92} & \textbf{75.27} & 74 \\
  \midrule
  $33.3\%$ & SFT & 28.50 & 79.27 & 71.71 & 92 \\
   & OPSD & 29.36 & 78.90 & 70.37 & 126 \\
   & ResiSight & \textbf{25.39} & \textbf{80.73} & \textbf{75.80} & 76 \\
  \bottomrule
 \end{tabular}
\end{wraptable}
\paragraph{Existence questions.}
Panel (c) of Figure~4 uses all $1{,}124$ GQA Test-Dev balanced questions whose
official detailed type is an existence question. For $579$ of them the queried
object is absent from the scene graph (reference \ans{No}), and for $545$ it is
present (reference \ans{Yes}). We count final answers that begin with \ans{yes}. On
absent objects this is the rate of affirming an absent object (lower is
better). On present objects it is the rate of recognizing a present one
(higher is better). Missing final answers and answers that are neither
\ans{yes} nor \ans{no} count as not \ans{yes}, and denominators include all
questions in each group.
Table~\ref{tab:gqa_existence} reports these rates with existence accuracy,
the share of all $1{,}124$ questions answered with the correct \ans{Yes} or \ans{No}.

At every retention, ResiSight has the lowest \ans{Yes} rate for absent
objects, $1.56$ to $3.97$ points below OPSD, and the highest for present
objects. Its fewer false affirmations therefore do not come from answering
\ans{No} more often overall. ResiSight also gives the fewest answers that are
neither \ans{yes} nor \ans{no} ($73$ to $76$, versus $89$ to $126$ for the
other two adapters). Because the three adapters answer the same questions from
the same retained tokens, these rates support the role of CBCG and PHR in
discouraging claims about absent objects.

\begin{wraptable}{R}{0.42\textwidth}
 \centering\footnotesize
 \setlength{\tabcolsep}{4pt}
 \caption{Existence accuracy (\%) on the $1{,}124$ GQA existence questions
 for SFT, OPSD, and ResiSight under each ranking and requested retention.
 \textbf{Bold} marks the best adapter in each row.}
 \label{tab:gqa_selectors}
 \begin{tabular}{@{}llccc@{}}
  \toprule
  Ranking & $r$ & SFT & OPSD & ResiSight \\
  \midrule
  FastV & $11.1\%$ & 66.01 & 67.70 & \textbf{68.59} \\
   & $22.2\%$ & 70.64 & 71.17 & \textbf{74.91} \\
   & $33.3\%$ & 71.89 & 71.35 & \textbf{76.78} \\
  \midrule
  PDrop & $11.1\%$ & 68.33 & 69.31 & \textbf{71.98} \\
   & $22.2\%$ & 69.40 & 70.91 & \textbf{75.00} \\
   & $33.3\%$ & 71.09 & 71.35 & \textbf{75.80} \\
  \midrule
  VisPruner & $11.1\%$ & 70.28 & 69.40 & \textbf{74.29} \\
   & $22.2\%$ & 72.33 & 70.73 & \textbf{75.27} \\
   & $33.3\%$ & 71.71 & 70.37 & \textbf{75.80} \\
  \bottomrule
 \end{tabular}
\end{wraptable}
\paragraph{Other selection rules.}
The same three adapters are also evaluated with FastV-derived and
PDrop-derived rankings without retraining. Table~\ref{tab:gqa_selectors}
reports their existence accuracy on the same $1{,}124$ questions under all
three rankings.

ResiSight has the highest existence accuracy in all nine combinations of
ranking and retention, $0.89$ to $4.89$ points above the stronger of the two
baselines. Under FastV and PDrop it also gives far fewer answers that are
neither \ans{yes} nor \ans{no} ($22$ to $32$, versus $68$ to $83$ for SFT and
OPSD). The
advantage on existence questions therefore carries over from VisPruner to the
two rankings used without retraining.